\documentclass[letterpaper]{article}
\usepackage[ccby]{aaai2027}
\usepackage[hyphens]{url}
\usepackage{graphicx}
\usepackage{natbib}
\usepackage{caption}
\usepackage{amsmath,amssymb,amsthm,mathtools}
\usepackage{booktabs}
\usepackage{algorithm}
\usepackage{algorithmic}
\newtheorem{theorem}{Theorem}[section]
\newtheorem{proposition}[theorem]{Proposition}
\newtheorem{lemma}[theorem]{Lemma}
\newtheorem{corollary}[theorem]{Corollary}
\newtheorem{assumption}[theorem]{Assumption}
\theoremstyle{definition}
\newtheorem{definition}[theorem]{Definition}
\newtheorem{example}[theorem]{Example}
\theoremstyle{remark}
\newtheorem{remark}[theorem]{Remark}

\newcommand{\R}{\mathbb{R}}
\newcommand{\cC}{\mathcal{C}}
\newcommand{\cK}{\mathcal{K}}
\newcommand{\End}{\operatorname{End}}
\newcommand{\range}{\operatorname{range}}
\newcommand{\spann}{\operatorname{span}}
\newcommand{\sgm}{\sigma}
\newcommand{\T}{^{\mathsf T}}
\newcommand{\norm}[1]{\left\lVert #1\right\rVert}
\newcommand{\abs}[1]{\left\lvert #1\right\rvert}
\newcommand{\ip}[2]{\left\langle #1,#2\right\rangle}

\title{Exact Hessian-Commutant Learning of Orthogonal Multi-Head Softmax Attention}
\author{Yutong Zhang\textsuperscript{\rm 1}, Yifan Zhu\textsuperscript{\rm 2}, Yaoran Yang\textsuperscript{\rm 1}, Peisong He\textsuperscript{\rm 3}\corresponding}
\affiliations{\textsuperscript{\rm 1}School of Mathematics, Sichuan University, Chengdu, China\\
\textsuperscript{\rm 2}College of Computer Science, Sichuan University, Chengdu, China\\
\textsuperscript{\rm 3}School of Cyber Science and Engineering, Sichuan University, Chengdu, China\\
\{yutongzhang, zyfan, yangyaoran\}@stu.scu.edu.cn, gokeyhps@scu.edu.cn}

\begin{document}
\maketitle
\begin{abstract}
A scalar-output attention layer combines the responses of all its heads. We recover each head's merged score matrix and value vector under an unknown orthogonal decomposition of the entire input space. Each head scores queries and keys using only its own subspace, has a nonzero value vector there, and has a score matrix invertible on that subspace. In input dimension $d$, we query $d$ first-token Hessian matrices and $d$ scalar outputs on pairs of tokens. A matrix commutes with all the probe Hessians if and only if it acts as one scalar on each head subspace. We find such a matrix with distinct scalars. Its eigenspaces reveal the head subspaces and their dimensions. Repeated-token outputs then give the sum of the value vectors. Projecting this sum separates the values, and the Hessians give the score matrices. This recovers the heads up to permutation in polynomial time in an exact-real spectral model. For noisy queries, we bound the error in the estimated space of commuting matrices and use observed eigenvalue gaps to certify head subspaces. Experiments measure parameter recovery from noisy Hessians and noisy scalar outputs.
\end{abstract}

\begin{links}
    \link{Code}{https://github.com/anetigone/hessian-commutant-attention}
\end{links}

\section{Introduction}
Multi-head attention combines several heads in one output \citep{vaswani2017attention}. \citet{bhattamishra2026queries} recover one merged head from scalar outputs, show that unrestricted heads can be indistinguishable, and propose Hessian queries for orthogonal heads. We establish when these queries identify the individual head subspaces.

\begin{figure*}[t]
\centering
\includegraphics[width=\textwidth]{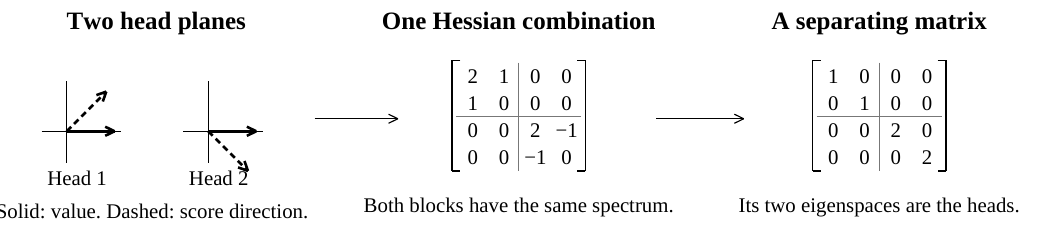}
\caption{Two heads in their hidden coordinates, with value along the first axis of each head. The probe gives the two heads score directions $(1,1)$ and $(1,-1)$. Its scaled Hessian has two blocks with identical eigenvalues. Under \eqref{eq:orthogonal}--\eqref{eq:excitation}, commuting with all probes permits only one scale per head. The example on the right assigns the two heads distinct scalars.}
\label{fig:overview}
\end{figure*}

We repeat a coordinate vector and vary only the first token (Figure~\ref{fig:overview}). Under our recovery conditions, any matrix commuting with all these input Hessians rescales each head subspace. Finding one with distinct scales separates the heads. Repeated-token outputs determine the total value vector. Projection recovers the individual values, and the Hessians give the scores.

On a fixed orthogonal decomposition, almost every choice of merged parameters has nonzero head values and score blocks invertible on their subspaces. Singular blocks can give different decompositions with identical outputs. We characterize exactly when the commutation equations still force one scalar per head, and bound recovery errors for noisy Hessians and Hessians estimated from noisy scalar outputs.

\section{Problem Setting and Related Work}
\subsection{Related Work}
Active queries have been used to identify concept classes, neural networks,
and components of deployed models
\citep{angluin1988queries,bshouty2013queries,chen2021relu,tramer2016stealing,carlini2024stealing}.
For a single head, \citet[Theorem~4.1]{bhattamishra2026queries} recover
$(W,v)$ with $O(d^2)$ scalar value queries. With multiple heads,
\citet[Appendix~C.1]{bhattamishra2026queries} derive the two-token
Hessian identity and propose simultaneous block diagonalization to find the
unknown orthogonal head subspaces.
We establish when these blocks identify the heads. Our $d$ first-token Hessian queries each return a $d\times d$ matrix with $d(d+1)/2$ upper-triangular entries. We also need $d$ scalar outputs. Coordinatewise centered differences take $2d^3+d$ scalar calls in all, including the repeated-token outputs. Our matrix solve builds on simultaneous block diagonalization \citep{murota2010block,maehara2011error}.

For general heads, \citet{kim2026multihead} group heads with equal score
matrices and recover the resulting canonical representation by rational
interpolation.
For known canonical head count $H$, they use $4Hd^2-2H+1$ scalar value queries
of length up to $2H+1$ and succeed almost surely over random directions.
For orthogonal heads satisfying our recovery conditions, we infer the head count and subspaces from length-two queries.

Under passive sampling, \citet{chen2025multihead} study multi-head
attention and \citet{yau2024linearattention} give a polynomial-time PAC
algorithm for linear attention.

\subsection{Orthogonal Attention Model}

A token is a column $x_i\in\R^d$. In head $h$, let
$Q_h,K_h\in\R^{r_h\times d}$ be the query and key maps,
$V_h\in\R^{m_h\times d}$ the value map, and $o_h\in\R^{m_h}$ the
head's scalar readout. The last token produces the query $Q_hx_N$.
Its scaled dot product with key $K_hx_i$ is $x_i\T W_hx_N$ for
$W_h=K_h\T Q_h/\sqrt{r_h}$. The scalar value of token $i$ is
$o_h\T V_hx_i=x_i\T v_h$ for $v_h=V_h\T o_h$.
For $N\geq1$ the rows of $X\in\R^{N\times d}$ are $x_i\T$. Within each head, softmax converts the token scores to weights. Summing the
weighted token values over all heads gives
\begin{equation}
\label{eq:model}
f_N(X)=\sum_{h=1}^H\sum_{i=1}^N
\frac{\exp(x_i\T W_hx_N)}{\sum_{r=1}^N\exp(x_r\T W_hx_N)}x_i\T v_h.
\end{equation}
The same merged parameters are used at every sequence length. We assume an
unknown orthogonal direct sum
\begin{equation}
\label{eq:orthogonal}
\R^d=U_1\oplus\cdots\oplus U_H,
\quad v_h\in U_h\setminus\{0\},
\quad W_h=P_hW_hP_h,
\end{equation}
where $P_h$ projects orthogonally onto $U_h$ and $d_h=\dim U_h$. The
dimensions may differ and each score block can be nonsymmetric. Our
sufficient excitation condition is
\begin{equation}
\label{eq:excitation}
W_h|_{U_h}\in\mathrm{GL}(U_h),\qquad h\in[H].
\end{equation}
Since $W_h=P_hW_hP_h$, the condition is equivalent to $\range(W_h)=U_h$. In a factored
implementation it requires $r_h\ge d_h$. Our genericity statement concerns
the merged block parameters.

We seek the merged parameters $(W_h,v_h)$ up to head permutation. Their
factors admit changes of internal basis \citep{wang2025original,wang2025gauge}.
Table~\ref{tab:notation} summarizes the notation.

\begin{table}[t]
\centering
\begin{tabular}{@{}ll@{}}
\toprule
Symbol & Meaning\\
\midrule
$d,H,N$ & Token dimension, head count, length\\
$U_h,d_h,P_h$ & Head subspace, dimension, projector\\
$W_h,v_h$ & Merged score matrix and value vector\\
$e_j,E_{ab}$ & Coordinate vector and $e_a e_b\T$\\
$M_j$ & Scaled first-token Hessian at repeated $e_j$\\
$\cC(M)$ & Matrices commuting with all $M_j$\\
$\Pi_{\mathcal S}$ & Projector onto a matrix subspace\\
\bottomrule
\end{tabular}
\caption{Notation for the model and the recovery algorithm.}
\label{tab:notation}
\end{table}

The learner queries \eqref{eq:model} at sequence length two, so every
response comes from $f_2$. A value call chooses $X\in\R^{2\times d}$ and returns $f_2(X)$. An
\emph{affine Hessian call} chooses a base sequence $X_0$ and directions
$D_1,\ldots,D_m$ with $\norm{D_a}_F\leq1$, and returns
\begin{equation*}
\bigl(D^2f_2(X_0)[D_a,D_b]\bigr)_{a,b=1}^m.
\end{equation*}
One returned $d\times d$ Hessian counts as one call.

\subsection{Affine Hessian Queries}

For a general smooth reparameterization $\Psi$, the chain rule gives
\begin{align}
\label{eq:chain}
D^2(f\circ\Psi)(z)[u,v]
={}&D^2f(\Psi(z))[D\Psi(z)u,D\Psi(z)v]\nonumber\\
&+Df(\Psi(z))[D^2\Psi(z)[u,v]].
\end{align}

For an affine probe the gradient term vanishes, as it does for any probe
with $D^2\Psi(0)=0$ at the query point. For $\Psi(t)=X_0+t^2D/2$ the
second derivative of the pullback at zero is $Df(X_0)[D]$. We count
operations in a unit-cost exact-real model with field operations, equality
and order tests, Gaussian elimination, and symmetric eigendecomposition.

\section{Hessian-Commutant Identification}
\subsection{A Family of Two-Token Hessians}

Following \citet[Appendix~C.1]{bhattamishra2026queries}, for $j\in[d]$ let
\begin{equation}
\label{eq:probe}
X_j(z)=\begin{bmatrix}(z+e_j)\T\\e_j\T\end{bmatrix},
\qquad
M_j=4\nabla_z^2 f_2(X_j(z))\big|_{z=0}.
\end{equation}
The $d$ coordinate directions vary the first token, hold the second fixed, and have unit Frobenius norm.

\begin{lemma}
\label{lem:hessian}
Let $w_{h,j}=W_he_j$ and $\sgm(t)=e^t/(1+e^t)$. Then
\begin{align}
\label{eq:pullback}
f_2(X_j(z))
&=e_j\T\sum_{h=1}^Hv_h
 +\sum_{h=1}^H\sgm(z\T w_{h,j})z\T v_h,\\
M_j&=\sum_{h=1}^H
\bigl(w_{h,j}v_h\T+v_hw_{h,j}\T\bigr).\nonumber
\end{align}
Consequently, $P_gM_jP_h=0$ for $g\neq h$.
\end{lemma}

\begin{proof}
For head $h$, the two logits differ by $z\T W_he_j$, so the first-token
weight is $\sgm(z\T w_{h,j})$. Its output is
$e_j\T v_h+\sgm(z\T w_{h,j})z\T v_h$, proving
\eqref{eq:pullback}. For $g(z)=\sgm(w\T z)v\T z$, differentiation and
$\sgm'(0)=1/4$ give
$\nabla^2g(0)=(wv\T+vw\T)/4$. Both vectors in the $h$th summand lie in
$U_h$, proving block diagonality.
\end{proof}

Since the head blocks act on mutually orthogonal subspaces,

\begin{align}
\label{eq:rank-bound}
\operatorname{rank}(M_j)
&=\sum_h\operatorname{rank}(P_hM_jP_h)\\
&\leq\sum_h\min\{2,\dim U_h\}\leq\min\{d,2H\}.
\end{align}

For example, in $d=4$ take orthonormal vectors
$u_1=(e_1+e_3)/\sqrt2$, $u_2=e_2$,
$u_3=(e_1-e_3)/\sqrt2$, $u_4=e_4$.
Let $U_1=\spann\{u_1,u_2\}$, $U_2=\spann\{u_3,u_4\}$,
$W_h=P_h$, $v_1=u_2$, and $v_2=u_4$. Each block of $M_1$ has
eigenvalues $\pm1/\sqrt2$, so $M_1$ has rank four. Each eigenvalue of $M_1$ occurs in both heads, so its eigenspaces alone do not identify either head. Here $M_2=2u_2u_2\T$ and $M_4=2u_4u_4\T$ each reveal one value direction. Applying $M_1$ to those directions gives the remaining directions $u_1/\sqrt2$ and $u_3/\sqrt2$.
\subsection{When the Hessians Separate the Heads}
We call the symmetric matrix contributed by one head in
Lemma~\ref{lem:hessian} a star. Each star and each nonempty product of stars
has rank at most two. When the score directions span the head subspace,
linear combinations of these products give every matrix on that subspace.

\begin{lemma}
\label{lem:star}
Let $v\neq0$ and let $w_1,\ldots,w_q$ span a real inner-product space $U$. The matrices $S_i=w_iv\T+vw_i\T$, together with the identity, generate every linear map on $U$ by sums, scalar multiples and products. A matrix on $U$ commutes with all $S_i$ only if it is a scalar multiple of $I_U$.
\end{lemma}

\begin{proof}
Write $v=\sum_i\alpha_iw_i$. The generated algebra contains
$Q=vv\T=\frac12\sum_i\alpha_iS_i$ and, by linearity, every
$S_w=wv\T+vw\T$. Since
\begin{equation*}
S_wQ=\norm v^2wv\T+(w\T v)vv\T,
\end{equation*}
it contains $wv\T$. Left multiplication by $Q$ similarly gives $vw\T$.
For arbitrary $u,w\in U$,
\begin{equation*}
\frac{1}{\norm v^2}(uv\T)(vw\T)=uw\T.
\end{equation*}
Rank-one maps span all matrices on $U$, and only scalar multiples of the identity commute with all of them.
\end{proof}

Define the full matrix commutant
\begin{equation*}
\cC(M)=\{A\in\R^{d\times d}:AM_j=M_jA\text{ for every }j\}.
\end{equation*}

\begin{theorem}
\label{thm:splitting}
Under \eqref{eq:orthogonal}--\eqref{eq:excitation},
\begin{equation}
\label{eq:exact-commutant}
\cC(M)=\left\{\sum_{h=1}^Hc_hP_h:c_h\in\R\right\}.
\end{equation}
Hence any commutant element with pairwise distinct block scalars has precisely
the $U_h$ as eigenspaces and the $P_h$ as spectral projectors.
\end{theorem}

\begin{proof}
For $A\in\cC(M)$ write $A_{g,h}=P_gAP_h:U_h\to U_g$. Block diagonality of
$M_j$ makes commutation equivalent to
\begin{equation}
\label{eq:intertwine}
A_{g,h}(P_hM_jP_h)=(P_gM_jP_g)A_{g,h}
\quad\text{for all }g,h,j.
\end{equation}
For $a=(a_1,\ldots,a_d)\T$, set $M(a)=\sum_ja_jM_j$ and
\begin{equation*}
S_k(a)=P_kM(a)P_k=W_ka\,v_k\T+v_ka\T W_k\T.
\end{equation*}
Fix $g\neq h$ and put $T=A_{g,h}$. Taking the same linear combination in
\eqref{eq:intertwine} gives $TS_h(a)=S_g(a)T$. If $a\in U_h$, orthogonality
and two-sided support imply $W_ga=0$, so $TS_h(a)=0$. Surjectivity of
$W_h|_{U_h}$ yields
\begin{equation*}
T(wv_h\T+v_hw\T)=0\qquad\text{for every }w\in U_h.
\end{equation*}
Taking $w=v_h$ gives $Tv_h=0$. Substitution then gives $Tw=0$ for all $w$.
Thus every off-diagonal block vanishes.

For a diagonal block on $U_h$, the observed generators are
$(W_he_j)v_h\T+v_h(W_he_j)\T$. The score directions $W_he_j$ span $U_h$ by
\eqref{eq:excitation}, so Lemma~\ref{lem:star} forces the commuting block to
be $c_hI_{U_h}$. This proves one inclusion in \eqref{eq:exact-commutant}. The
reverse follows from block diagonality. Distinct scalars give the stated
spectral decomposition.
\end{proof}

\subsection{Which Score Matrices Identify the Heads?}
For fixed orthogonal subspaces of dimensions $d_1,\ldots,d_H$, use
orthonormal block coordinates. Failure of the nonzero-value or invertibility
condition is equivalent to vanishing of the polynomial
\[
\prod_h\det(W_h|_{U_h})\prod_h\norm{v_h}^2.
\]
Identity score blocks and nonzero values make this polynomial nonzero. Thus for any fixed decomposition the recovery conditions hold on an open dense set of full Lebesgue measure (the complement of a polynomial zero set). For randomly drawn subspaces they hold almost surely if the conditional parameter distribution has a density for almost every decomposition.

Some singular models give identical outputs at every sequence length. Let
$d=H=3$, set all $W_h=0$, and take the head values to be either
\[
(e_1,2e_2,3e_3)\quad\text{or}\quad
\big(\tfrac32(e_1+e_2),\tfrac12(-e_1+e_2),3e_3\big).
\]
The two triples define different sets of three orthogonal lines. Both sums equal
$s=e_1+2e_2+3e_3$, hence both functions equal
$N^{-1}\sum_i x_i\T s$. Thus, if the decomposition is unknown, even values at every sequence length
cannot distinguish these two models. If the decomposition is supplied,
restricting tokens to one subspace isolates the corresponding head, as in
\citet[Appendix~C.1]{bhattamishra2026queries}.

The Hessians can still identify heads with singular scores. Equation~\eqref{eq:exact-commutant} holds exactly under the following joint conditions. Each two-dimensional head has a full-rank score block. In every head of dimension at least three, $\spann(\{v_h\}\cup\range W_h)=U_h$. A one-dimensional head can have any score, but at most one line in the model can have score zero. For example, take
$U_1=\spann\{e_1,e_2,e_3\}$, $U_2=\spann\{e_4\}$,
$v_1=e_3$, $W_1=\operatorname{diag}(1,1,0,0)$, $v_2=e_4$, and
$W_2=e_4e_4\T$. Although $W_1$ has rank two, its range and $v_1$
span $U_1$, and the Hessians separate both heads.

A rank-one score block on a plane contributes only multiples of one symmetric matrix to the probes, so that matrix commutes with all of them. For a rank-two score block in three dimensions whose value lies outside the score range, two independent score directions give stars whose images intersect in the line spanned by the value vector. A commuting matrix preserves this line, and commutation with each star forces the same scaling on its score direction. This argument covers score ranges of codimension one and dimension at least two.

\section{Deterministic Exact Recovery}
\subsection{Finding the Head Eigenspaces}
A matrix in the commutant reveals the head subspaces if it assigns a different eigenvalue to each head.

\begin{lemma}
\label{lem:moment}
Let $B_1,\ldots,B_H$ be any basis of the space in
\eqref{eq:exact-commutant}, and define
\begin{equation*}
C(t)=\sum_{k=1}^Ht^{k-1}B_k,
\qquad R_H=(H-1)\binom H2.
\end{equation*}
At least one integer $t\in\{1,\ldots,R_H+1\}$ gives exactly $H$ distinct
eigenvalues.
\end{lemma}

\begin{proof}
Write $B_k=\sum_h b_{h,k}P_h$. Heads $g$ and $h$ have the same eigenvalue in $C(t)$ exactly at the roots of
$p_{g,h}(t)=\sum_k(b_{g,k}-b_{h,k})t^{k-1}$. If this polynomial were identically zero, every basis matrix would act by the same scalar on $U_g$ and $U_h$. This is impossible because their span contains $P_g$. There are at most $H-1$ roots per pair, hence at most $R_H$ values of $t$ at which any two heads have the same eigenvalue.
\end{proof}

\subsection{Recovering the Value Vectors and Score Matrices}
Even with a known subspace, Hessians alone can leave a sign ambiguity for a single head. With $z=x_1-x_2$, the output is
$x_2\T v+\sgm(z\T W x_2)z\T v$. Since $\sgm(-t)=1-\sgm(t)$, changing $(W,v)$ to $(-W,-v)$ subtracts $(x_1+x_2)\T v$ from the output. This linear difference disappears from every length-two affine Hessian.

Now query two copies of the same token, $(x,x)$. Head $h$ returns $x\T v_h$ because both tokens have this value and their attention weights sum to one. Thus

\begin{equation}
\label{eq:repeated-token}
f_2\!\left(\begin{bmatrix}x\T\\x\T\end{bmatrix}\right)
=x\T s,
\qquad s=\sum_hv_h.
\end{equation}
The $d$ choices $x=e_j$ recover $s$, and orthogonality gives
$v_h=P_hs$.

To recover column $w=W_he_j$, form $S=P_hM_jP_h=wv_h\T+v_hw\T$. Multiplying by $v_h$ gives
$Sv_h=\norm{v_h}^2w+(w\T v_h)v_h$ and
$v_h\T Sv_h=2\norm{v_h}^2(w\T v_h)$. Therefore
\begin{equation}
\label{eq:star-inverse}
w=\frac{Sv_h}{\norm{v_h}^2}
-\frac{v_h\T Sv_h}{2\norm{v_h}^4}v_h.
\end{equation}
Using \eqref{eq:star-inverse} for $j=1,\ldots,d$ gives the full score matrix $W_h$.

\begin{algorithm}[t]
\caption{Recovering the heads from length-two Hessians and values}
\label{alg:exact}
\begin{algorithmic}[1]
\STATE Use the length-two probes \eqref{eq:probe} to obtain the scaled Hessians $M_1,\ldots,M_d$.
\STATE Solve $AM_j=M_jA$ for all $j$ to obtain a basis
$B_1,\ldots,B_K$ of $\cC(M)$.
\FOR{$t=1,\ldots,1+(K-1)\binom K2$}
\STATE Form $C(t)=\sum_{k=1}^Kt^{k-1}B_k$.
\IF{$C(t)$ has exactly $K$ distinct eigenvalues}
\STATE Record its orthogonal spectral projectors and exit the loop.
\ENDIF
\ENDFOR
\STATE Query \eqref{eq:repeated-token} at each $e_j$ to obtain $s$.
\STATE Recover each $v_h$ by projection and each $W_he_j$ by
\eqref{eq:star-inverse}.
\RETURN The pairs $(W_h,v_h)$, up to permutation.
\end{algorithmic}
\end{algorithm}

\begin{theorem}
\label{thm:exact}
Under \eqref{eq:orthogonal}--\eqref{eq:excitation},
Algorithm~\ref{alg:exact} finds the head count $H$ and recovers every merged pair $(W_h,v_h)$ exactly, up to head order. It makes $d$ affine Hessian calls and $d$ value calls, all at length two, and uses polynomially many operations in the exact-real spectral model.
\end{theorem}

\begin{proof}
Theorem~\ref{thm:splitting} gives $K=\dim\cC(M)=H$ and shows that all matrices in the commutant are symmetric. By Lemma~\ref{lem:moment}, the search finds one whose spectral projectors are the $P_h$. Equations \eqref{eq:repeated-token} and \eqref{eq:star-inverse} recover the value vectors and score matrices. Division is valid because $v_h\ne0$. The commutation equations form a homogeneous linear system with $d^2$ unknowns and at most $d^3$ scalar equations. Since $H\le d$, the search tests at most $1+(d-1)\binom d2=O(d^3)$ symmetric $d\times d$ matrices. These steps use Gaussian elimination, symmetric eigendecomposition, and matrix arithmetic.
\end{proof}

The multiplicity of each eigenvalue of the selected matrix gives the dimension of its head. All $2d$ query inputs can be chosen in advance.
\subsection{Computational Cost and a Randomized Solver}
Define $\mathfrak L_M(A)=(AM_j-M_jA)_{j=1}^d$. The commutant is its kernel. To compute it, the deterministic solver can diagonalize the smaller square matrix representing
\[
\mathfrak L_M^*\mathfrak L_M(A)
=\sum_j(M_j^2A+AM_j^2-2M_jAM_j).
\]
Kronecker products give this $d^2$-by-$d^2$ matrix in $O(d^5)$ arithmetic operations. Dense diagonalization costs $O(d^6)$ operations and $O(d^4)$ storage. Testing the $O(H^3)$ candidates $C(t)$ fits the same operation bound. The search integers require $O(\log(2H))$ bits and their powers through degree $H-1$ require $O(H\log(2H))$ bits. These bit counts describe the search coefficients. The arithmetic costs assume exact real numbers and symmetric eigendecomposition. Table~\ref{tab:exact} times a different implementation that takes the singular value decomposition (SVD) of the rectangular system, at $O(d^7)$ operations and $O(d^5)$ storage.

For heads satisfying \eqref{eq:excitation}, a randomized solver uses the same Hessians. Draw independent standard Gaussian vectors $a_1,\ldots,a_d,b\in\R^d$ and diagonalize $S=\sum_iM(a_i)^2$. Use its eigenvectors as graph vertices. Join distinct eigenvectors $q_k,q_\ell$ if $q_k\T M(b)q_\ell\ne0$. With probability one, $S$ has distinct eigenvalues and each connected component spans one head subspace. Within $U_h$, an eigenvector $q_k$ with $q_k\T v_h\ne0$ connects almost surely to every other eigenvector there. Entries between heads are zero. One probe per coordinate suffices to construct a candidate with distinct eigenvalues, establishing the almost-sure claim by the nonzero discriminant polynomial. Given dense $M_j$, the solver uses $O(d^4)$ operations and $O(d^3)$ storage including inputs.

\subsection{Value Queries on a Known Subspace}

Let the columns of $E\in\R^{d\times m}$ form an orthonormal basis for a known head subspace. On tokens in this subspace all other heads have zero value. Using each basis column as both tokens gives the coordinates $\widetilde v=E\T v\ne0$. To find $\widetilde W=E\T WE$, choose basis vectors $r_a$ with $r_a\T\widetilde v\ne0$. For example, take $r_1=\widetilde v$ and $r_a=\widetilde v+q_a$ for a basis $q_2,\ldots,q_m$ of $\widetilde v^\perp$. The two-token query $(E(e_b+r_a),Ee_b)$ returns
\[
 e_b\T\widetilde v+\sgm(r_a\T\widetilde W e_b)r_a\T\widetilde v .
\]
Subtracting the known first term and dividing by $r_a\T\widetilde v$ gives the sigmoid probability $p$. Its logit is $L_{a,b}=r_a\T\widetilde We_b$, so $\widetilde W=R^{-\T}L$ for $R=[r_1\ \cdots\ r_m]$. This uses $m+m^2$ value queries and exact logarithms. Algorithm~\ref{alg:exact} uses the rational inverse in \eqref{eq:star-inverse}.

\section{Recovery from Approximate Hessians}
\label{sec:stability}

For noisy Hessians we look for matrices $A$ with small squared residual on the observed matrices. For a family $M$ this residual is $\norm{\mathfrak L_M(A)}_F^2=\sum_j\norm{AM_j-M_jA}_F^2$. In the exact model assume $\cK=\ker\mathfrak L_M=\spann\{P_h\}$. The first $H$ singular values are zero in increasing order. If $H<d^2$, the next one, $\gamma=\sigma_{H+1}$, is the gap above zero. Let $\Pi_{\mathcal S}$ denote orthogonal projection onto a matrix space $\mathcal S$ in the Frobenius inner product. For $d=H=1$ the exact and estimated spaces coincide.

\begin{theorem}
\label{thm:stability}
Assume $H<d^2$, $\ker\mathfrak L_M=\spann\{P_h\}$, and
$\max_j\norm{\widehat M_j-M_j}_F\leq\eta$.
Let $\varepsilon=2\sqrt d\,\eta$.
If $2\varepsilon<\gamma$, the right singular vectors of
$\mathfrak L_{\widehat M}$ for its $H$ smallest singular values span a unique subspace
$\widehat\cK$ satisfying
\begin{equation}
\label{eq:subspace-bound}
\norm{\Pi_{\widehat\cK}-\Pi_\cK}_{\mathrm{op}}\leq 2\varepsilon/\gamma .
\end{equation}
\end{theorem}

\begin{proof}
The perturbation of the commutator operator has norm at most $\varepsilon$,
since $\norm{[A,\widehat M_j-M_j]}_F\leq2\eta\norm A_F$.
Weyl's inequality places the first $H$ observed singular values at or
below $\varepsilon$ and the next at or above $\gamma-\varepsilon$.
Every $A\in\widehat\cK$ with $\norm A_F=1$ has observed residual at most
$\varepsilon$ and exact residual at most $2\varepsilon$. The exact residual is
at least $\gamma\norm{A-\Pi_\cK A}_F$. For two subspaces of the same
dimension, the maximum of $\norm{A-\Pi_\cK A}_F$ over these unit matrices
equals the projector distance in \eqref{eq:subspace-bound}.
\end{proof}

If a lower bound $2\varepsilon<\underline\gamma\le\gamma$ is known, count the observed singular values below $\underline\gamma/2$ to obtain $H$. Once $H<d^2$ is known, Weyl's inequality also gives $\gamma\ge\widehat\sigma_{H+1}-\varepsilon$ from the observed $(H+1)$st singular value. Under the theorem's assumptions, symmetric observations give only symmetric matrices in $\widehat\cK$. The operator $\mathfrak L_{\widehat M}^*\mathfrak L_{\widehat M}$ preserves both symmetric and skew-symmetric matrices, and every unit skew-symmetric matrix has observed residual at least $\gamma-\varepsilon>\varepsilon$.

To estimate an unknown head count, form $R=[M_1s\ \cdots\ M_ds]$, where $s=\sum_hv_h$. On $U_h$ its block equals $(\norm{v_h}^2I+v_hv_h\T)W_h|_{U_h}$. An invertible $R$ certifies full excitation and nonzero head values. For $d>1$ we have $\gamma\ge\sigma_{\min}(R)/(\sqrt2\norm s)$. Form $\widehat R$ from the observed columns $\widehat M_j\widetilde s$. With $\norm{\widetilde s-s}\le\nu$, set $u=\norm{\widetilde s}+\nu$ and $b_R^2=\sum_j(\eta u+\nu\norm{\widehat M_j}_{\rm op})^2$. Since $\norm{\widehat R-R}_{\rm op}\le b_R$, use $(\sigma_{\min}(\widehat R)-b_R)/(\sqrt2u)$ for $\underline\gamma$ if $u>0$ and the ratio exceeds $2\varepsilon$. If the test fails, it leaves the count undetermined. A singular head can fail this test even when its exact Hessians identify it.

\subsection{Certifying the Projectors and Parameters}

Let $\delta_K$ be a certified upper bound on the distance between the estimated and exact commutant spaces in \eqref{eq:subspace-bound}, for example $2\varepsilon/\underline\gamma$. For $H\ge2$, choose $\widehat C\in\widehat\cK$ with $\norm{\widehat C}_F=1$. Sort the eigenvalues of $\widehat C_{\rm sym}=(\widehat C+\widehat C\T)/2$. Let $G$ be the smallest of the $H-1$ largest gaps between consecutive eigenvalues. If $G>6\delta_K$, split the list at these gaps. The eigenvectors in each group define a projector $\widehat P_h$. After matching groups to heads,
\begin{equation}
\label{eq:projector-bound}
\max_h\norm{\widehat P_h-P_h}_{\rm op}
\leq \frac{2\delta_K}{G-4\delta_K} .
\end{equation}
The exact projection $C_\star=\Pi_\cK\widehat C$ has at most $H$ distinct eigenvalues. Its ordered eigenvalues differ from those of $\widehat C_{\rm sym}$ by at most $\delta_K$. Each selected gap therefore separates two head eigenvalues, and the smallest separation between distinct head eigenvalues is at least $G-2\delta_K$. Applying the spectral-projector perturbation bound on a circle around each head eigenvalue, of radius half this separation, gives \eqref{eq:projector-bound}. The test applies to the chosen $\widehat C$. For $H=1$ the only projector is $I$.

For a matched head, let $p$ bound $\norm{\widehat P-P}_{\rm op}$ and set $e=p\norm s+\nu$. Then $\widehat v=\widehat P\widetilde s$ satisfies $\norm{\widehat v-v}\le e$. For symmetric $\widehat M_j$, apply \eqref{eq:star-inverse} to the projected matrix $\widehat P\widehat M_j\widehat P$ and estimated value vector $\widehat v$. If $e<\norm v$, the error in each score column satisfies
\begin{equation}
\label{eq:noisy-score}
\norm{\widehat w_j-w_j}
\leq \frac{\eta+2p\norm{M_j}_F+2e\norm{w_j}}
{\sqrt2\,(\norm v-e)},\qquad w_j=We_j .
\end{equation}
The numerator bounds the residual obtained by inserting the true column $w_j$ into the observed equation for $\widehat w_j$. The least-squares inverse of $w\mapsto w\widehat v\T+\widehat v w\T$ has norm at most $1/(\sqrt2\norm{\widehat v})$. Taking the root sum of squares over columns bounds $\norm{\widehat W-W}_F$. With known separation between exact head eigenvalues, the same perturbation argument bounds that candidate directly.

\subsection{Finite Differences of Scalar Values}

With only scalar outputs, we estimate the Hessian of each probe response $F_j(z)=f_2(X_j(z))$. Fix $R>0$ and let $L>0$ bound $\norm{D^4F_j(z)}_{\rm op}$ for every $j$ and $\norm z\le R$. If $\max_h\norm{W_h}_{\rm op}\le B_W$ and $\sum_h\norm{v_h}\le B_v$, the product rule applied to the sigmoid probe gives the bound $L=C B_v(B_W^3+RB_W^4)$. Choose $0<\sqrt2\,t\le R$. Centered differences use three scalar values per diagonal entry and four per mixed entry. Multiplying the estimated Hessian by four gives $\widehat M_j$. If each scalar output has error at most $\tau$, the scaled estimate satisfies
\begin{equation}
\label{eq:fd-error}
\max_j\norm{\widehat M_j-M_j}_F
\leq d\left(\tfrac23Lt^2+16\tau t^{-2}\right).
\end{equation}
The $2d^3+d$ scalar queries include $d$ center values, which estimate $s$ to error $\nu\le\sqrt d\,\tau$. For $\tau>0$, the step $t=(24\tau/L)^{1/4}$ minimizes the upper bound when $\sqrt2\,t\le R$, giving error at most $8d\sqrt{2L\tau/3}$. A constant offset in the scalar outputs cancels in the differences, so the actual Hessian error can be smaller.

For tokens $(a+z,a)$, the response satisfies $F_a(0)=a\T s$ and $F_a(z)-F_a(-z)=z\T s$. The repeated-token queries estimate $s$, so a single additional call at $z$ suffices to estimate both $F_a(z)$ and $F_a(-z)$. The same $s$ gives the center. Using all coordinate anchors costs $d+d^2(d+1)/2$ scalar calls.

Suppose all head values are nonzero and the score blocks are invertible. If $q\ge\max_h d_h$ anchors are sampled from a joint density, their exact Hessians and $d$ repeated-token values recover the heads almost surely. Finite differences use $d+qd(d+1)/2$ scalar calls. For $d=6$ and head widths at most two, each of two anchors uses six coordinate directions and fifteen pairwise sums, giving $6+2\cdot21=48$ calls. On 20 models with three two-dimensional heads, using step $0.01$ and supplying $H$ to separate the heads numerically gave median worst-head relative score error $1.9\times10^{-5}$.

\section{Numerical Evaluation}
\label{sec:experiments}

We drew a Gaussian matrix and used its QR decomposition to generate orthogonal head subspaces. Within each head we sampled the left and right singular vectors of the score matrix independently.
For Table~\ref{tab:exact} we matched recovered heads to generating heads and took the largest error over heads for each quantity. We measured projector error in operator norm, value error in Euclidean norm divided by $\norm{v_h}$, and score error in Frobenius norm divided by $\norm{W_h}_F$. Counting singular values at or below $10^{-9}\max(1,\sigma_{\max})$ gave the correct head count in all 200 models. The largest error was $7.83\times10^{-13}$. Across 1,200 random probe matrices, each head block had rank at most two and the full matrices reached rank eight. In 2,000 integer searches for $C(t)$ with $2\le H\le6$, no trial needed more than four integers.

\begin{table}[t]
\centering
\begin{tabular}{lrrrr}
\toprule
Head dimensions & $P$ & $v$ & $W$ & Time (ms)\\
\midrule
2-2       & 0.86 & 0.62 & 0.68 & 0.814\\
2-2-2     & 1.38 & 1.27 & 1.33 & 1.62\\
3-3-2     & 1.97 & 1.92 & 1.82 & 4.99\\
4-3-3     & 2.38 & 1.80 & 1.95 & 12.0\\
3-3-3-3   & 3.66 & 3.19 & 3.35 & 26.5\\
\bottomrule
\end{tabular}
\caption{Median errors in units of $10^{-15}$ and median wall-clock time
for 40 models per head profile, using the rectangular SVD solver.}
\label{tab:exact}
\end{table}

\begin{figure*}[t]
\centering
\includegraphics[width=0.48\textwidth]{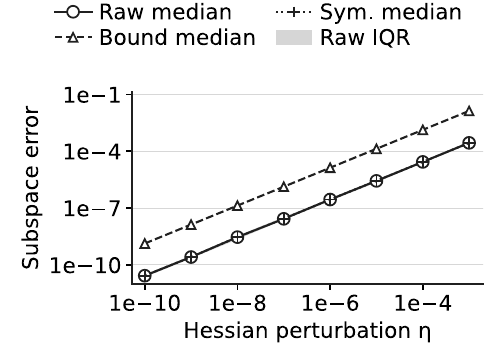}
\includegraphics[width=0.48\textwidth]{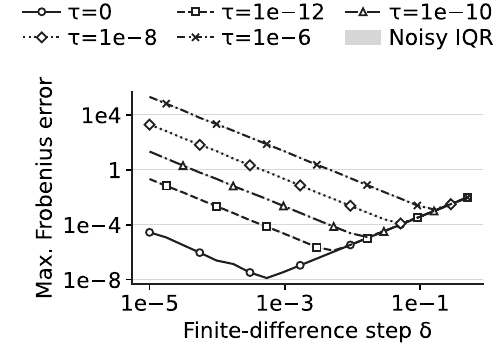}
\caption{The left panel compares error in the estimated commutant space under symmetric matrix noise with its deterministic upper bound. The right panel shows the Frobenius error of the scaled finite differences under bounded uniform noise in scalar outputs. Curves show medians. Bands show interquartile ranges for the raw subspace error (left) and for positive scalar-noise levels (right).}
\label{fig:stability-fd}
\end{figure*}

Figure~\ref{fig:stability-fd} compares noise added to Hessians with noise added to scalar outputs. Across 320 Hessian-noise trials with $d=9$, $H=3$, and $10^{-10}\le\eta\le10^{-3}$, the largest ratio of raw subspace error to its bound was $0.04494$. Setting the count threshold with the true gap gave the correct $H$ throughout. To test the conditional projector bound we used the true projectors to choose a matrix and group its eigenvalues. The largest ratio of projector error to this bound was $0.00723$. We supplied the exact total value vector $s$ for parameter recovery. For the sampled noise, log--log fits of median errors against noise level gave slopes $1.00141$ for the commutant space, $0.99878$ for projectors, $1.01155$ for values, and $1.00071$ for scores.

We evaluated softmax directly on 40 independent models, each at four step sizes. The median error of the differences scaled by four had log--log slope $1.99976$ against step size. At the smallest step, $0.003$, the median relative error without this scaling was $0.7500001$. On a separate $d=6$ model, 1,620 evaluations of the full matrix family gave a noiseless slope of $1.99991$ for $10^{-3}\le t\le0.15$. Across four positive noise levels, the step minimizing median error on the 20-point grid had slope $0.24737$ against noise level, and the corresponding error had slope $0.49882$.

We reduced the smallest singular value $s_{\min}$ of a four-dimensional score block to zero. For $10^{-8}\le s_{\min}\le10^{-1}$, a log--log fit of the gap $\sigma_{H+1}$ against $s_{\min}$ gave slope $0.99996$. At zero the commutant dimension rose from two to three. Thus $\sigma_3=0$, although the first positive singular value $\sigma_4$ had median $0.8722$.

\paragraph{Larger models.}
We tested the Gaussian solver at six input dimensions from 16 to 512, with $H=2,4,8$, equal head dimensions, and three seeds per configuration. It recovered all 54 counts. The largest projector error was at most $5.19\times10^{-10}$. At $d=512$ the median times were $0.1983$, $0.3675$, and $0.8575$ seconds for $H=2,4,8$, respectively. The simulator used the generating factors to apply linear combinations of Hessians to vectors. The solver used these products to build low-rank approximations. The single-BLAS-thread timings include these products and parameter recovery. They exclude model generation and acquisition of dense Hessians from a layer.

\paragraph{Noisy observations.}
On 20 models with three heads of width three, we tested four noise levels with $\nu=\eta$. Using only the noisy measurements and error budgets, the method certified a count in 72 of 80 runs and projectors in 60. All returned counts were correct and all certified projectors satisfied their bounds. We used the largest observed gap $G$ among 64 candidates. At $\eta=10^{-4}$, the median projector error was $2.62\times10^{-5}$, compared with $3.51\times10^{-4}$ for graph spectral clustering given the same observations and count. At $10^{-2}$, the test certified 12 counts and no projectors. In a separate experiment, reducing one head's value norm from $1$ to $10^{-4}$ raised the norm of the inverse in \eqref{eq:star-inverse} from $0.707$ to $7.07\times10^3$.

\paragraph{Recovering parameters from scalar outputs.}
We queried 15 four-dimensional models at four scalar-noise levels, using 132 two-token queries per run. Given bounds on the score and value norms, \eqref{eq:fd-error} converts the scalar error budget into a Hessian error bound. At $\tau=10^{-12},10^{-10},10^{-8}$ all 45 runs returned the correct count and finite score-error bounds valid for every head. At $\tau=10^{-6}$ none of the 15 runs certified a count. At $\tau=10^{-8}$ the median relative score-error bound was $1.58$ and the median measured relative error was $1.21\times10^{-4}$.

\paragraph{Trained layers.}
We paired each of two student types (orthogonal heads or independently factored heads) with each of the same two teacher types, using three seeds per pairing. We measured recovery against each trained student's own parameters. All six orthogonal students had relative score error at most $1.06\times10^{-14}$. Those trained on independently factored teachers had held-out relative prediction errors of $0.315$--$0.436$. For all six independently factored students the estimated commutant had dimension one, and Hessians rebuilt from the recovered parameters had relative residuals of $0.600$--$0.776$.

In a second test we kept four width-eight heads in $d=32$ and varied the alignment of their key, query, and value input spaces. Across 20 seeds the solver found four components for every aligned model and one for every model with independently rotated spaces. The recovered models' median relative held-out prediction errors were $2.10\times10^{-14}$ and $0.386$, respectively.

\section{Discussion}

A layer can enforce orthogonal support by learning a shared orthogonal basis and assigning disjoint coordinates to each head's query, key and value maps. Standard heads may overlap. For a layer near an orthogonal reference $(W_h,v_h)_h$, suppose the changes in head $h$ are bounded by $a_h$ in score operator norm and $b_h$ in value Euclidean norm. Expanding its two outer products bounds the change in each $M_j$ in Frobenius norm by $2\sum_h(a_h\norm{v_h}+b_h\norm{W_h}_{\rm op}+a_hb_h)$. These parameter bounds let us apply the stability estimates to the reference subspaces.

For nonorthogonal head subspaces in direct sum, assume $\range(W_h)=U_h$, $v_h\in U_h\setminus\{0\}$ and $\sum_h W_h$ invertible. Orthogonal projection can mix heads. Solve $AM_j=M_jA\T$ and discard directions whose trace pairing $\operatorname{tr}(AB)$ vanishes for every solution $B$. The remaining independent head scales determine the oblique projectors, using $d$ calls of each type and positive square roots. For $p$ output coordinates and orthogonal heads with invertible score blocks, solve the commutation equations across all outputs. Each head is identifiable if its value matrix has a nonzero column. This costs $d$ vector-valued calls of each type, or $pd$ coordinate calls of each type.

Two overlapping heads $(W,v)$ and $(-W,v)$ assign complementary weights to each token. Their summed output is $(x_1+x_2)\T v$ for every $W$, so length-two queries cannot recover their scores. With vector output, a single readout can erase a head. Keeping all coordinates retains its signal whenever its value matrix is nonzero.

The spectral gap and the smallest head value norm both affect stability. Recovery from passive samples and noisy recovery for oblique heads remain open.

\section*{Acknowledgments}
We used OpenAI's Codex to develop and check proofs, revise the text, and implement and run computational checks.
\bibliography{references}

\clearpage
\appendix
\section{Overview of the Technical Appendix}

For each basis vector, start with two copies and vary only the first token.
The Hessian with respect to this perturbation maps each head subspace into itself.
We solve for matrices that commute with all the measured Hessians. Under the
conditions of Theorem~\ref{thm:singular-criterion-supp}, each such matrix
acts as a scalar multiple of the identity on each head. If the scalars are
distinct across heads, the eigenspaces are exactly the head subspaces.

Querying the model on two identical copies of each basis vector gives one
coordinate of the sum of the value vectors per query. Projecting that sum onto
each recovered head subspace gives its value vector. With those vectors, the
same Hessians determine the columns of the score matrices.

\subsection{Recovering two heads by hand}
Consider two one-dimensional heads in a two-dimensional input space. The learner can query the layer in its input coordinates but does not know the head directions. To generate the observations, set
\[
 u_1=\tfrac15(3,4)\T,\qquad u_2=\tfrac15(-4,3)\T,\qquad
 P_h=u_hu_h\T .
\]
Take $W_1=2P_1$, $W_2=-9P_2/4$, $v_1=3u_1$ and $v_2=2u_2$. Each score matrix is invertible on its own line, including the head with a negative score coefficient.

For a line head with $W_h=\lambda_h P_h$ and $v_h=b_hu_h$, the column $W_he_j$ is $\lambda_h(u_h)_j u_h$. Its contribution to the scaled probe Hessian $M_j$ is therefore $2\lambda_h b_h(u_h)_jP_h$. The two contributions to $M_1$ have the same coefficient, while those to $M_2$ differ. Multiplying each returned Hessian by four gives the two matrices below. The other two queries give the scalar outputs
\begin{align*}
 M_1&=\tfrac{36}{5}I,&
 M_2&=\tfrac{48}{5}P_1-\tfrac{27}{5}P_2,\\
 f_2(e_1,e_1)&=\tfrac15,& f_2(e_2,e_2)&=\tfrac{18}{5}.
\end{align*}
Here $f_2(x,x)$ denotes the response to the token pair $(x,x)$. Every nonzero input direction is an eigenvector of $M_1$, so the first Hessian alone does not identify either head. The eigenvalues of $M_2$ are $48/5$ and $-27/5$. The learner can obtain the projector onto the first eigenspace by subtracting the smaller eigenvalue times $I$ and dividing by the eigenvalue difference. This gives
\[
 P_1=(5M_2+27I)/75,\qquad P_2=I-P_1 .
\]
The labels 1 and 2 here simply name the two recovered lines. In higher dimensions a single probe can give repeated eigenvalues across heads, which is why Algorithm~\ref{alg:exact} searches the matrices that commute with all probes.

The two scalar outputs give $s=(1,18)\T/5$. Projecting it onto the recovered lines gives $P_1s=3u_1$ and $P_2s=2u_2$. On a line with $v_h=b_hu_h$, Equation~\eqref{eq:star-inverse} reduces to $W_he_j=(u_h\T M_j u_h)u_h/(2b_h)$. It yields the columns
\begin{align*}
 (W_1e_1,W_1e_2)&=(6u_1/5,8u_1/5),\\
 (W_2e_1,W_2e_2)&=(9u_2/5,-27u_2/20).
\end{align*}
These columns recover the two score matrices in the input coordinates. Choosing the opposite unit vector on a recovered line changes the sign of $b_h$ as well and leaves the reconstructed columns unchanged.

The scalar outputs matter even though $M_2$ already identifies both lines in this example. Replacing the first head's actual parameters by $(-W_1,-v_1)$ preserves each term in every scaled probe Hessian. Its contribution to the repeated-token output changes sign, so the reading at $(e_1,e_1)$ changes from $1/5$ to $-17/5$. This separates two parameter choices that the Hessians alone cannot distinguish.

\section{Model and Fixed-Length Query Oracles}
\label{sec:model-supp}

\subsection{Functional Model and Orthogonal Support}

Let $d\geq1$, write $[d]=\{1,\ldots,d\}$, and let $e_1,\ldots,e_d$ be
the standard basis of $\R^d$. Each token $x_i$ is a column in $\R^d$.
For a positive integer $N$, let $X\in\R^{N\times d}$ have rows $x_i\T$.
The final token $x_N$ is the query. The attention weight, one-head output,
and total output are respectively
\begin{align}
\label{eq:weights-supp}
a_i(X;W)&=\frac{\exp(x_i\T W x_N)}{\sum_{r=1}^N\exp(x_r\T W x_N)},\\
\label{eq:one-head-supp}
f_{W,v,N}^{(1)}(X)&=\sum_{i=1}^Na_i(X;W)x_i\T v,\\
\label{eq:multi-head-supp}
f_{W,v,N}^{(H)}(X)&=\sum_{h=1}^Hf_{W_h,v_h,N}^{(1)}(X).
\end{align}
Write $f_N=f_{W,v,N}^{(H)}$ for the model with all $H$ heads. A conventional
attention scale can be absorbed into $W_h$. For each head the recovery targets are the
score matrix $W_h$ that appears in the logits and its value vector $v_h$.
Different internal query/key factorizations can give the same $W_h$
\citep{wang2025original,wang2025gauge}.

\begin{assumption}
\label{ass:orthogonal-supp}
There are unknown, nonzero, mutually orthogonal subspaces $U_1,\ldots,U_H$
such that
\begin{equation}
\label{eq:direct-sum-supp}
\R^d=U_1\oplus\cdots\oplus U_H,
\qquad d_h=\dim U_h,
\qquad \sum_hd_h=d.
\end{equation}
Writing $P_h$ for the orthogonal projector onto $U_h$, each head satisfies
\begin{equation}
\label{eq:support-supp}
v_h=P_hv_h\neq0,
\qquad W_h=P_hW_hP_h.
\end{equation}
Thus $W_h$ maps $U_h$ into itself and vanishes on $U_h^\perp$.
This support assumption allows any real square matrix on $U_h$, including
a singular one.
\end{assumption}

\subsection{Value and Affine Hessian Access}

\begin{definition}
\label{def:oracle-supp}
A value query chooses $X\in\R^{2\times d}$ and returns $f_{W,v,2}^{(H)}(X)$.
An affine Hessian query chooses a base point $X_0\in\R^{2\times d}$ and
directions $D_1,\ldots,D_m\in\R^{2\times d}$ with $\norm{D_a}_F\leq1$,
and returns
\begin{equation}
\label{eq:affine-hessian-oracle-supp}
\left(D^2f_{W,v,2}^{(H)}(X_0)[D_a,D_b]\right)_{a,b=1}^m.
\end{equation}
The returned entries are the second partial derivatives at $z=0$ of
$z\mapsto f_2(X_0+\sum_a z_aD_a)$. Our probes use $m=d$ directions, so
one Hessian query returns a full $d\times d$ matrix.
\end{definition}

\begin{lemma}
\label{lem:repeated-token-supp}
For every $x\in\R^d$,
\begin{equation}
\label{eq:repeated-token-supp}
f_{W,v,2}^{(H)}\!\left(
\begin{bmatrix}x\T\\x\T\end{bmatrix}\right)
=x\T\sum_{h=1}^Hv_h.
\end{equation}
\end{lemma}

\begin{proof}
Both tokens have value $x\T v_h$ in head $h$, and their attention weights
sum to one. Summing the resulting $x\T v_h$ over the heads gives the formula.
\end{proof}

\subsection{The Chain Rule for Probe Hessians}

\begin{proposition}
\label{prop:affine-necessity-supp}
For smooth $f$ and $\Psi$,
\begin{align}
\label{eq:chain-rule-supp}
D^2(f\circ\Psi)(z)[u,v]
={}&D^2f(\Psi(z))[D\Psi(z)u,D\Psi(z)v]\nonumber\\
&+Df(\Psi(z))[D^2\Psi(z)[u,v]].
\end{align}
For an affine probe, $D^2\Psi=0$. A curved probe can contribute a
first-derivative term even when $f$ is linear.
\end{proposition}

\begin{proof}
Differentiate the first-order chain rule once more. If $D^2\Psi$ vanishes at
the base point, the second term vanishes there for every $f$. This holds for
affine probes and also at $t=0$ for $\Psi(t)=X_0+tD+t^3E$. For the linear
response $f(X)=\ip{G}{X}_F$ and the curved input $\Psi(t)=X_0+t^2D/2$,
the response along the probe has second derivative $\ip{G}{D}_F$ at zero.
\end{proof}

\subsection{Exact-Real Computation Model}

We treat oracle responses as exact real numbers. The orthogonal recovery
algorithm uses field arithmetic, equality and order tests, Gaussian
elimination, and eigendecomposition of real symmetric matrices. Runtime
counts operations in this unit-cost model. The value-only construction in
Lemma~\ref{lem:known-subspace-supp} also uses exact logarithms.

\section{Probe Hessians and Their Ranks}
\label{sec:hessian-supp}

The two-token probe and its Hessian formula are due to
\citet[Appendix~C]{bhattamishra2026queries}.

\subsection{Length-Two Hessian Identity}

For $j\in[d]$, define
\begin{equation}
\label{eq:probe-supp}
X_j(z)=
\begin{bmatrix}(z+e_j)\T\\e_j\T\end{bmatrix},
\qquad
M_j=4\nabla^2 F_j(0),
\end{equation}
where $F_j:\R^d\to\R$ is given by $F_j(z)=f_2(X_j(z))$. The query returns the
$d\times d$ Hessian with respect to $z$, holding the second token fixed.
We multiply it by four to obtain $M_j$. The Hessian with respect to both
tokens would have size $2d\times2d$. The $a$th probe direction has first
row $e_a\T$ and second row zero, so its Frobenius norm is one. Let
$w_{h,j}=W_he_j$ and $\sgm(t)=e^t/(1+e^t)$.

\begin{lemma}
\label{lem:hessian-supp}
Under Assumption~\ref{ass:orthogonal-supp},
\begin{align}
\label{eq:F-form-supp}
f_{W,v,2}^{(H)}(X_j(z))
&=e_j\T\sum_{h=1}^Hv_h
 +\sum_{h=1}^H\sgm(z\T w_{h,j})z\T v_h,\\
\label{eq:M-form-supp}
M_j&=\sum_{h=1}^H
\left(w_{h,j}v_h\T+v_hw_{h,j}\T\right).
\end{align}
Consequently,
\begin{align}
\label{eq:block-supp}
P_gM_jP_h&=0\quad(g\neq h),\\
P_hM_jP_h&=w_{h,j}v_h\T+v_hw_{h,j}\T.
\end{align}
\end{lemma}

\begin{proof}
For head $h$, the two logits are
\begin{equation*}
\ell_{1,h}(z)=(z+e_j)\T W_he_j,
\qquad
\ell_{2,h}(z)=e_j\T W_he_j.
\end{equation*}
Their difference is $z\T W_he_j=z\T w_{h,j}$, so the first attention weight
is $\sgm(z\T w_{h,j})$. The head contribution equals
\begin{align*}
&\sgm(z\T w_{h,j})(z+e_j)\T v_h
 +(1-\sgm(z\T w_{h,j}))e_j\T v_h\\
&\hspace{2em}=e_j\T v_h+\sgm(z\T w_{h,j})z\T v_h.
\end{align*}
Summing proves \eqref{eq:F-form-supp}. For
$g(z)=\sgm(w\T z)v\T z$,
\begin{equation*}
\nabla g(z)=\sgm'(w\T z)(v\T z)w+\sgm(w\T z)v.
\end{equation*}
Differentiating again at zero and using $\sgm'(0)=1/4$ yields
\begin{equation*}
\nabla^2g(0)=\tfrac14(wv\T+vw\T).
\end{equation*}
Multiplication by four proves \eqref{eq:M-form-supp}. Both $w_{h,j}$ and
$v_h$ lie in $U_h$, so their outer products vanish on the other head
subspaces. This gives the block identities.
\end{proof}

For every probe, the gradient $\nabla F_j(0)=\frac12\sum_hv_h$ depends
only on the sum of the value vectors. The Hessian also depends on the score
matrix column $W_he_j$ of each head.

\subsection{Ranks of the Probe Matrix and Its Head Blocks}

\begin{proposition}
\label{prop:rank-supp}
For every $j$,
\begin{align}
\label{eq:rank-supp}
\operatorname{rank}(M_j)
&=\sum_{h=1}^H\operatorname{rank}(P_hM_jP_h)\\
&\leq\sum_{h=1}^H\min\{2,d_h\}
\leq\min\{d,2H\}.
\end{align}
The rank of $M_j$ can exceed two even when every $W_h$ is invertible on its own head subspace.
\end{proposition}

\begin{proof}
Equation~\eqref{eq:block-supp} is an orthogonal block decomposition, so ranks
add. Each block is the sum of two maps of rank at most one and acts on a
$d_h$-dimensional space, giving the bound. Example~\ref{ex:rank-four-supp} attains rank four.
\end{proof}

\begin{example}
\label{ex:rank-four-supp}
In $\R^4$, let
\begin{align*}
u_1&=(e_1+e_3)/\sqrt2,&u_2&=e_2,\\
u_3&=(e_1-e_3)/\sqrt2,&u_4&=e_4,
\end{align*}
and set
$U_1=\spann\{u_1,u_2\}$,
$U_2=\spann\{u_3,u_4\}$,
$W_1=P_1$, $W_2=P_2$, $v_1=u_2$, and $v_2=u_4$. Each score matrix acts
as the identity on its own head subspace. Since
$W_1e_1=u_1/\sqrt2$ and $W_2e_1=u_3/\sqrt2$,
\begin{equation*}
M_1=\frac1{\sqrt2}
\left(u_1u_2\T+u_2u_1\T+u_3u_4\T+u_4u_3\T\right).
\end{equation*}
In the orthonormal basis $(u_1,u_2,u_3,u_4)$, this is the direct sum of two
matrices $\frac1{\sqrt2}\begin{bmatrix}0&1\\1&0\end{bmatrix}$. Each block has eigenvalues $1/\sqrt2$ and $-1/\sqrt2$, giving
$\operatorname{rank}(M_1)=4$.
\end{example}

\section{When the Hessians Identify the Heads}
\label{sec:algebra-supp}

For a fixed value vector $v$, write $S_w=wv\T+vw\T$ for the symmetric
matrix contributed by score direction $w$. We call this matrix a star.
Write $\End(U)$ for the space of all linear maps from $U$ to itself. The
algebra generated by the stars consists of linear combinations of the
identity and products of stars.

\subsection{The Within-Head Star Algebra}

\begin{lemma}
\label{lem:star-supp}
Let $U$ be a real inner-product space, $v\in U\setminus\{0\}$, and let
$w_1,\ldots,w_q$ span $U$. Set $S_i=w_iv\T+vw_i\T$. The unital real
algebra generated by $S_1,\ldots,S_q$ is $\End(U)$. Consequently, their
commutant inside $\End(U)$ is $\{cI_U:c\in\R\}$.
\end{lemma}

\begin{proof}
Because the $w_i$ span $U$, write $v=\sum_i\alpha_iw_i$. The generated
algebra is a vector space and therefore contains
\begin{equation*}
\frac12\sum_i\alpha_iS_i=vv\T=:Q.
\end{equation*}
It also contains $S_w=wv\T+vw\T$ for every $w\in U$. Right multiplication
by $Q$ gives
\begin{equation}
\label{eq:separate-rank-one-supp}
S_wQ=\norm v^2wv\T+(w\T v)vv\T.
\end{equation}
Subtracting $(w\T v)Q$ and dividing by $\norm v^2$ shows that
$wv\T$ belongs to the algebra. Similarly,
\begin{equation*}
QS_w=(v\T w)vv\T+\norm v^2vw\T
\end{equation*}
shows that $vw\T$ belongs to it. Thus for arbitrary $u,w\in U$,
\begin{equation}
\label{eq:rank-one-product-supp}
\frac1{\norm v^2}(uv\T)(vw\T)=uw\T
\end{equation}
is in the generated algebra. Rank-one maps span $\End(U)$. In a basis of
$U$, commuting with each matrix that has a single 1 on the diagonal and
zeros elsewhere forces a map to be diagonal. Commuting with the matrices
that have a single 1 off the diagonal then forces all diagonal entries to agree.
\end{proof}

\begin{assumption}
\label{ass:excitation-supp}
Under Assumption~\ref{ass:orthogonal-supp}, the columns of each head's
score matrix span its entire subspace,
\begin{equation}
\label{eq:excitation-supp}
\spann\{W_he_1,\ldots,W_he_d\}=U_h.
\end{equation}
\end{assumption}

\begin{lemma}
\label{lem:excitation-equivalence-supp}
Under Assumption~\ref{ass:orthogonal-supp}, each head satisfies the
following equivalences.
\begin{align*}
\spann\{W_he_j:j\in[d]\}=U_h
&\quad\Longleftrightarrow\quad \range(W_h)=U_h,\\
&\quad\Longleftrightarrow\quad W_h|_{U_h}\in\mathrm{GL}(U_h).
\end{align*}
\end{lemma}

\begin{proof}
The standard basis spans $\R^d$, so its images span $\range(W_h)$.
By \eqref{eq:support-supp}, $W_h$ vanishes on $U_h^\perp$ and maps $U_h$
into itself. Thus $\range(W_h)=\range(W_h|_{U_h})\subseteq U_h$.
The range equals $U_h$ precisely when $W_h|_{U_h}$ is onto. This is
equivalent to invertibility because the restriction is a square matrix.
\end{proof}

\subsection{Exact Commutant Splitting}

Given the probe matrices $M_j$, we can solve the following linear equations
in the entries of $A$. Their solution space is the common commutant,
\begin{equation}
\label{eq:commutant-supp}
\cC(M)=\{A\in\R^{d\times d}:AM_j=M_jA\text{ for all }j\in[d]\}.
\end{equation}

\begin{theorem}
\label{thm:splitting-supp}
Under Assumptions~\ref{ass:orthogonal-supp} and
\ref{ass:excitation-supp},
\begin{equation}
\label{eq:exact-commutant-supp}
\cC(M)=\left\{\sum_{h=1}^Hc_hP_h:c_h\in\R\right\}.
\end{equation}
If the coefficients $c_h$ in $C=\sum_hc_hP_h$ are pairwise distinct,
the eigenspace for $c_h$ is $U_h$ and its orthogonal projector is $P_h$.
\end{theorem}

\begin{proof}
Let $A\in\cC(M)$ and define
$A_{g,h}=P_gAP_h:U_h\to U_g$. Since every $M_j$ is block diagonal,
$AM_j=M_jA$ is equivalent, block by block, to
\begin{equation}
\label{eq:block-intertwine-supp}
A_{g,h}(P_hM_jP_h)=(P_gM_jP_g)A_{g,h}
\quad\text{for all }g,h,j.
\end{equation}
For $a=(a_1,\ldots,a_d)\T$, let
\begin{align}
M(a)&=\sum_{j=1}^da_jM_j,\\
S_k(a)&=P_kM(a)P_k
=W_ka\,v_k\T+v_ka\T W_k\T.
\label{eq:Sk-supp}
\end{align}
For any specified $a$, the measured matrices give $M(a)$ by a linear
combination. Its block $S_k(a)$ has the displayed form because
$\sum_ja_jW_ke_j=W_ka$.

Fix $g\neq h$ and write $T=A_{g,h}$. Taking the same linear combination in
\eqref{eq:block-intertwine-supp} yields
\begin{equation}
\label{eq:T-intertwine-supp}
TS_h(a)=S_g(a)T\qquad\text{for every }a\in\R^d.
\end{equation}
For the proof, take any $a\in U_h$. Orthogonality gives $P_ga=0$, and
$W_g=W_gP_g$ then gives $W_ga=0$ and $S_g(a)=0$. Therefore
\begin{equation*}
T\left(W_ha\,v_h\T+v_h(W_ha)\T\right)=0
\quad\text{for every }a\in U_h.
\end{equation*}
By Lemma~\ref{lem:excitation-equivalence-supp}, $W_h|_{U_h}$ is onto, so
\begin{equation}
\label{eq:T-stars-supp}
T(wv_h\T+v_hw\T)=0
\quad\text{for every }w\in U_h.
\end{equation}
Set $w=v_h$. Then $2(Tv_h)v_h\T=0$. Since $v_h\neq0$, $Tv_h=0$.
Substitution into \eqref{eq:T-stars-supp} leaves
$(Tw)v_h\T=0$ for every $w$, so $Tw=0$ for every $w\in U_h$ and $T=0$.
Thus all off-diagonal blocks of $A$ vanish.

For the diagonal block $A_{h,h}$, equation~\eqref{eq:block-intertwine-supp}
says it commutes with all
\begin{equation*}
P_hM_jP_h=(W_he_j)v_h\T+v_h(W_he_j)\T.
\end{equation*}
The vectors $W_he_j$ span $U_h$, so Lemma~\ref{lem:star-supp} gives
$A_{h,h}=c_hI_{U_h}$. Hence every $A\in\cC(M)$ has the form on the
right of \eqref{eq:exact-commutant-supp}. Conversely, a matrix acting as
a scalar on each $U_h$ commutes with each block-diagonal $M_j$. If the
scalars are distinct across heads, each $U_h$ is a full eigenspace and
$P_h$ is its orthogonal projector.
\end{proof}

\subsection{Genericity on a Fixed Decomposition}

Fix orthogonal head subspaces $U_h$ of dimensions $d_h$. In orthonormal
bases of these subspaces, the score matrices and value vectors range over
the parameter space
\begin{equation}
\label{eq:fiber-supp}
\Theta(U_1,\ldots,U_H)
=\prod_{h=1}^H\left(\R^{d_h\times d_h}\times\R^{d_h}\right).
\end{equation}

\begin{theorem}
\label{thm:generic-supp}
For every fixed orthogonal decomposition, the parameters for which some
$v_h=0$ or the columns of some head's score matrix fail to span its subspace form a
proper real-algebraic subset of \eqref{eq:fiber-supp}. Its complement is
nonempty and Zariski open. In the usual Euclidean topology the complement
is open and dense, and it has full Lebesgue measure in this parameter space.
\end{theorem}

\begin{proof}
Let $B_h=W_h|_{U_h}$. By Lemma~\ref{lem:excitation-equivalence-supp},
the columns fail to span head $h$ exactly when $\det B_h=0$.
At least one head has a singular score block or a zero value vector
exactly when the following polynomial vanishes.
\begin{equation}
\label{eq:generic-poly-supp}
p((B_h,v_h)_h)=\prod_{h=1}^H\det(B_h)\prod_{h=1}^H\norm{v_h}^2.
\end{equation}
Taking $B_h=I$ and $v_h\ne0$ for every head gives $p\ne0$, so the
polynomial is not identically zero. Its zero set has Lebesgue measure zero and
empty Euclidean interior. The complement is therefore Zariski open, Euclidean
open and dense, and of full measure.
\end{proof}

The genericity statement uses the merged score matrices and value vectors in
\eqref{eq:fiber-supp} as parameters. A query/key factorization of width
smaller than $d_h$ forces $\operatorname{rank}(W_h)<d_h$, so its score
matrix is singular on that head.

\begin{corollary}
\label{cor:random-flags-supp}
Fix the head dimensions and draw the orthogonal subspaces from any
distribution on decompositions of those dimensions. If, for almost every
decomposition, the conditional distribution of $(B_h,v_h)_h$ has a density
with respect to Lebesgue measure in \eqref{eq:fiber-supp}, then
Theorem~\ref{thm:splitting-supp} holds with probability one.
\end{corollary}

\begin{proof}
Theorem~\ref{thm:generic-supp} makes the conditional failure probability zero
for almost every decomposition. Integrating this conditional probability gives
total failure probability zero.
\end{proof}

\subsection{Nonidentifiability and Singular Recoverability}

\begin{example}
\label{ex:degenerate-supp}
Let $d=H=3$ and set all score matrices to zero. Consider
\begin{align*}
v_1&=e_1,&v_2&=2e_2,&v_3&=3e_3,\\
v'_1&=\tfrac32(e_1+e_2),&
v'_2&=\tfrac12(-e_1+e_2),&v'_3&=3e_3.
\end{align*}
Each triple consists of pairwise orthogonal nonzero vectors spanning $\R^3$.
Their three lines therefore give a valid decomposition into head subspaces.
Both triples have sum $s=e_1+2e_2+3e_3$. With $W_h=0$, every head has
uniform attention, so for every $N$ and $X$,
\begin{equation}
\label{eq:degenerate-function-supp}
f_N(X)=\frac1N\sum_{i=1}^Nx_i\T s.
\end{equation}
The two models have different head directions in $\spann\{e_1,e_2\}$.
They give the same value at every input, and the linear function in
\eqref{eq:degenerate-function-supp} has zero Hessian along every affine
probe. Thus both query types give identical responses for the two models.

For the nonlinear probe with rows $t^2e_1\T$ and zero, either model
returns $t^2/2$. The second derivative at zero is one, in agreement with
Proposition~\ref{prop:affine-necessity-supp}.
\end{example}

\begin{example}
\label{ex:singular-supp}
Write $E_{ab}=e_ae_b\T$. In $\R^4$, let
\begin{align*}
U_1&=\spann\{e_1,e_2,e_3\},&U_2&=\spann\{e_4\},\\
v_1&=e_3,&W_1&=\operatorname{diag}(1,1,0,0),\\
v_2&=e_4,&W_2&=e_4e_4\T.
\end{align*}
Then $W_1|_{U_1}$ is singular, while
\begin{align*}
M_1&=E_{13}+E_{31},&M_2&=E_{23}+E_{32},\\
M_3&=0,&M_4&=2E_{44}.
\end{align*}
The eigenspaces of $M_4$ are $U_1$ and $U_2$, so any commuting matrix
preserves both. Write $B=(b_{ij})\in\R^{3\times3}$ for its block on
$U_1$. Commutation with $E_{13}+E_{31}$ gives
\begin{equation*}
b_{12}=b_{21}=b_{23}=b_{32}=0,
\quad b_{11}=b_{33},
\quad b_{13}=b_{31}.
\end{equation*}
Commutation with $E_{23}+E_{32}$ then gives
$b_{13}=b_{31}=0$ and $b_{22}=b_{33}$. Hence $B=cI_3$ and
\begin{equation*}
\cC(M)=\{\operatorname{diag}(c,c,c,s):c,s\in\R\}
=\spann\{P_1,P_2\}.
\end{equation*}
Here the score matrix has a two-dimensional range on the first head.
This range and the value vector span the full three-dimensional head subspace,
and the computed commutant separates it from the second head.
\end{example}

\subsection{A Criterion Including Singular Score Blocks}

Call a probe family exactly splittable if the common commutant of its
measured matrices equals $\spann\{P_1,\ldots,P_H\}$ for the true head
projectors. The next theorem characterizes this property in terms of the
underlying score matrices and value vectors, including singular score blocks.

\begin{theorem}
\label{thm:singular-criterion-supp}
Under Assumption~\ref{ass:orthogonal-supp}, put $\mathcal R_h=\range(W_h)\subseteq
U_h$, $\rho_h=\dim \mathcal R_h$, and $d_h=\dim U_h$. The probe family is exactly
splittable if and only if the following conditions hold.
\begin{enumerate}
\item For each head with $\rho_h>0$, either $\rho_h=d_h$, or
$\rho_h=d_h-1\geq2$ and $v_h\notin \mathcal R_h$.
\item At most one head has $\rho_h=0$. If such a head exists, $d_h=1$.
\end{enumerate}
\end{theorem}

\begin{proof}
For any $a\in U_h$, the combination $M(a)=\sum_j a_jM_j$ vanishes on the
other heads. Its restriction to $U_h$ is $S_w=wv_h\T+v_hw\T$, with
$w=W_ha$. As $a$ varies over $U_h$, $w$ ranges over $\mathcal R_h$ by
\eqref{eq:support-supp}. Thus a matrix commuting with all $M_j$ commutes
with each individual head star extended by zero to the other heads.
Conversely, each $M_j$ is a sum of such stars.

Consider a head of positive rank. Write $R=\mathcal R_h$, $r=\rho_h$, $v=v_h$, and $U=U_h$. Let
$V=R+\spann\{v\}$. The images of the stars together span $V$. Indeed, if
$w$ and $v$ are independent, the two coefficients in
$S_wx=w(v\T x)+v(w\T x)$ can be chosen independently by varying $x$.
Hence $\range(S_w)=\spann\{w,v\}$. For nonzero $w$ proportional to $v$,
the image is $\spann\{v\}$. Since the stars are symmetric, their common
kernel within $U$ is $V^\perp\cap U$. If $V\ne U$, every star vanishes on
this orthogonal complement and maps into $V$. The projector onto $V$
therefore commutes with every star and is nonscalar on this head.
Extending that projector by zero gives a member of the full commutant.

Now suppose $V=U$. If $v\in R$, then $R=U$ and Lemma~\ref{lem:star-supp}
gives a scalar commutant. If $v\notin R$, then $\dim U=r+1$. For $r=1$ all
stars are multiples of a single matrix $S_w$ for a nonzero $w\in R$.
This matrix commutes with every star and is nonscalar because $S_wv$
lies outside $\spann\{v\}$. For $r\geq2$ take independent
$w_1,w_2\in R$. A commuting operator $A$ on $U$ preserves both
$\range(S_{w_i})$, whose intersection is $\spann\{v\}$ since $v\notin R$.
Thus $Av=cv$. Applying $AS_wv=S_wAv$ and using
$S_wv=\norm v^2w+(w\T v)v$ gives $Aw=cw$ for every $w\in R$. Because
$U=R+\spann\{v\}$, this forces $A=cI_U$. This proves the first condition
for the diagonal blocks.

On a head with $W_h=0$, all stars are zero, so they commute with every
linear map on $U_h$. All these maps are scalar exactly when $d_h=1$.
If two heads have zero scores, a nonzero map from one to the other,
extended by zero elsewhere, commutes with every probe matrix. This proves
necessity of the second condition.

Finally, suppose both conditions hold. Let $T:U_h\to U_g$ be an
off-diagonal block of a matrix in the common commutant. Stars on head $h$
give $TS_w=0$. If $\rho_h>0$, their images span $U_h$, so $T=0$.
If $\rho_h=0$, then $\rho_g>0$. The stars on head $g$ give $S_wT=0$,
so the image of $T$ lies in their common kernel in $U_g$, which is zero.
Thus all off-diagonal blocks vanish. The diagonal blocks are scalar by the
preceding cases. Conversely, every matrix $\sum_h c_hP_h$ commutes with
the block-diagonal probe matrices.
\end{proof}

\section{Deterministic Recovery and Exact Query Complexity}
\label{sec:recovery-supp}

We test linear combinations of the commutant basis until we find one with a different eigenvalue on each head. Its eigenspaces then give the head subspaces.

\subsection{Finite Moment-Curve Search}

\begin{lemma}
\label{lem:moment-supp}
Suppose
$\cK=\{\sum_hc_hP_h:c_h\in\R\}$ has basis $B_1,\ldots,B_H$. Define
\begin{equation}
\label{eq:moment-supp}
C(t)=\sum_{k=1}^Ht^{k-1}B_k,
\qquad R_H=(H-1)\binom H2.
\end{equation}
At least one $t\in\{1,\ldots,R_H+1\}$ gives exactly $H$ distinct
eigenvalues.
\end{lemma}

\begin{proof}
Write $B_k=\sum_hb_{h,k}P_h$. For $g\neq h$, $C(t)$ has the same eigenvalue on $U_g$ and $U_h$ exactly when
\begin{equation*}
p_{g,h}(t)=\sum_{k=1}^H(b_{g,k}-b_{h,k})t^{k-1}=0.
\end{equation*}
The coefficient rows for $g$ and $h$ must differ. Otherwise every linear combination of the $B_k$ would act by the same scalar on both heads, whereas $P_g\in\cK$ acts as the identity on $U_g$ and as zero on $U_h$. Thus $p_{g,h}$ is a nonzero polynomial of degree at most $H-1$. Summing the root counts over $\binom H2$ pairs
excludes at most $R_H$ choices of $t$. At least one of the $R_H+1$ tested
integers therefore separates all heads.
\end{proof}

\subsection{Value-Only Recovery on a Supplied Subspace}

Appendix C of \citet{bhattamishra2026queries} recovers a head by restricting
inputs to its supplied subspace and inverting the sigmoid. We state this
construction with repeated tokens so that every query has length two.

\begin{lemma}
\label{lem:known-subspace-supp}
Under Assumption~\ref{ass:orthogonal-supp}, let $E\in\R^{d\times m}$ have
orthonormal columns spanning a known head
subspace $U$, and write $\widetilde v=E\T v\neq0$ and
$\widetilde W=E\T WE$. In a value-query model permitting exact evaluation of
the logit function, $m+m^2$ fixed-length value queries recover
$(\widetilde W,\widetilde v)$.
\end{lemma}

\begin{proof}
Restrict every token to $U$. For each other head $g$, orthogonality gives
$x_i\T v_g=0$ for every token. Thus the observed response is the output of
the selected head alone.

For $a\in[m]$, use $Ee_a$ as both tokens. By
Lemma~\ref{lem:repeated-token-supp}, the response is $e_a\T\widetilde v$, so
$m$ queries recover $\widetilde v$. Choose a basis
$r_1,\ldots,r_m$ such that $r_a\T\widetilde v\neq0$ for every $a$. One
explicit choice is $r_1=\widetilde v$ and
$r_a=\widetilde v+q_a$ for a basis
$q_2,\ldots,q_m$ of $\widetilde v^\perp$. To see independence, project a vanishing linear combination onto
$\widetilde v^\perp$. The independence of the $q_a$ forces all coefficients
for $a\geq2$ to vanish, and the remaining coefficient of $r_1$ is zero.

For each $a,b$, query the two tokens $E(e_b+r_a)$ and $Ee_b$. The selected head returns
\begin{equation}
\label{eq:known-subspace-response-supp}
e_b\T\widetilde v+
\sgm(r_a\T\widetilde We_b)r_a\T\widetilde v.
\end{equation}
Subtract $e_b\T\widetilde v$ from the response and divide by
$r_a\T\widetilde v\ne0$ to obtain the sigmoid value $p_{a,b}\in(0,1)$.
Applying the exact logit gives
\begin{equation*}
L_{a,b}=\log\frac{p_{a,b}}{1-p_{a,b}}
=r_a\T\widetilde We_b.
\end{equation*}
For $R=[r_1\ \cdots\ r_m]$, $L=R\T\widetilde W$, hence
$\widetilde W=R^{-\T}L$.
\end{proof}

\begin{remark}
Lemma~\ref{lem:known-subspace-supp} also recovers singular score matrices. Its linear
system is invertible because the chosen probe vectors form a basis.
\end{remark}

\subsection{Direct Fixed-Length Recovery from Projectors and Hessians}

\begin{lemma}
\label{lem:direct-supp}
Under Assumption~\ref{ass:orthogonal-supp}, given the exact projectors
$P_h$ and probe matrices $M_j$, $d$ repeated-token queries recover every
pair $(W_h,v_h)$.
\end{lemma}

\begin{proof}
For each $j$, query the pair $(e_j,e_j)$. By Lemma~\ref{lem:repeated-token-supp}, the response is the $j$th coordinate of $v_\Sigma=\sum_hv_h$. Orthogonality gives
\begin{equation}
\label{eq:v-project-supp}
v_h=P_hv_\Sigma.
\end{equation}
Fix $h,j$ and set
$S=P_hM_jP_h$, $v=v_h$, and $w=W_he_j$. By
Lemma~\ref{lem:hessian-supp}, $S=wv\T+vw\T$. Let $q=\norm v^2>0$. Then
\begin{equation*}
Sv=qw+(w\T v)v,
\qquad
v\T Sv=2q(w\T v).
\end{equation*}
Eliminating $w\T v$ gives
\begin{equation}
\label{eq:star-inverse-supp}
w=\frac{Sv}{\norm v^2}
-\frac{v\T Sv}{2\norm v^4}v.
\end{equation}
Applying this identity for every $j$ recovers all columns of $W_h$.
\end{proof}

\subsection{Algorithm and Exact Theorem}

\begin{algorithm}[t]
\caption{Exact fixed-length Hessian-commutant recovery}
\label{alg:exact-supp}
\begin{algorithmic}[1]
\REQUIRE Dimension $d$, length-two value oracle, and length-two affine Hessian oracle.
\FOR{$j=1,\ldots,d$}
\STATE Query $\nabla^2F_j(0)$ and set $M_j=4\nabla^2F_j(0)$.
\ENDFOR
\STATE Solve $AM_j=M_jA$ for all $j$ and take a basis $B_1,\ldots,B_K$.
\FOR{$t=1,\ldots,1+(K-1)\binom K2$}
\STATE Form $C(t)=\sum_{k=1}^Kt^{k-1}B_k$.
\IF{$C(t)$ has exactly $K$ distinct eigenvalues}
\STATE Record its orthogonal spectral projectors and exit the search loop.
\ENDIF
\ENDFOR
\FOR{$j=1,\ldots,d$}
\STATE Query $y_j=f_2([e_j\T;e_j\T])$.
\ENDFOR
\STATE Set $\widehat v_\Sigma=\sum_jy_je_j$.
\STATE Recover each value by projection and each score column by
\eqref{eq:star-inverse-supp}.
\RETURN All reconstructed merged heads.
\end{algorithmic}
\end{algorithm}

\begin{theorem}
\label{thm:main-supp}
Under Assumption~\ref{ass:orthogonal-supp} and the conditions of
Theorem~\ref{thm:singular-criterion-supp}, Algorithm~\ref{alg:exact-supp}
recovers $H$ and every merged head exactly, up to permutation. Full excitation
in Assumption~\ref{ass:excitation-supp} suffices. All queries have sequence
length two and can be fixed in advance. The algorithm makes $d$ affine
Hessian calls and $d$ value calls and uses polynomially many operations in
the stated exact-real spectral model.
\end{theorem}

\begin{proof}
Theorem~\ref{thm:singular-criterion-supp} gives
$K=H$, and every basis element is symmetric because it is a linear
combination of the $P_h$. Lemma~\ref{lem:moment-supp} identifies a matrix
whose spectral projectors are the $P_h$. Lemma~\ref{lem:direct-supp}
then recovers the values and score matrices.

The commutant equations form a homogeneous linear system with $d^2$ unknown entries of $A$ and at most $d^3$ scalar equations. Gaussian elimination finds a basis for its solution space in polynomially many arithmetic operations. Since $H\leq d$, the moment-curve loop tests at most
$1+(d-1)\binom d2=O(d^3)$ symmetric matrices of size $d$. All subsequent
operations are exact symmetric spectral decompositions, matrix arithmetic, and
division by the nonzero quantities $\norm{v_h}^2$.
\end{proof}

\begin{corollary}
\label{cor:profile-supp}
Under the hypotheses of Theorem~\ref{thm:main-supp}, $H=\dim\cC(M)$.
For a commutant element with distinct scalars on the heads, its eigenvalue
multiplicities give their dimensions up to ordering.
\end{corollary}

\begin{proof}
The head count follows from \eqref{eq:exact-commutant-supp}. When the coefficients in $C=\sum_hc_hP_h$ are pairwise distinct, the eigenspace for $c_h$ is $U_h$. Its dimension $\dim U_h=d_h$ is the multiplicity of $c_h$.
\end{proof}

\subsection{Randomized Splitting by a Sum of Squares}
\label{sec:randomized-supp}

The following algorithm groups eigenvectors into heads using the same
coordinate Hessians. Form $M(a)=\sum_{j=1}^d a_jM_j$. Draw $d+1$ independent standard Gaussian
vectors $a_1,\ldots,a_d,b\in\R^d$. Diagonalize
\[
S=\sum_{i=1}^d M(a_i)^2=Q\Lambda Q\T .
\]
Use the columns of $Q$ as the vertices of a graph. Connect columns $k$ and
$\ell$, $k\ne\ell$, when $(Q\T M(b)Q)_{k\ell}\ne0$. For each connected
component return the projector onto the span of its columns.

\begin{proposition}
\label{prop:randomized-supp}
Suppose Assumptions~\ref{ass:orthogonal-supp} and~\ref{ass:excitation-supp} hold and the probe Hessians are exact. With probability one, $S$ has distinct eigenvalues and the eigenvectors in each connected component span one head subspace. The number of components is then $H$.
\end{proposition}

\begin{proof}
Fix an orthonormal basis $u_{h,1},\ldots,u_{h,d_h}$ of each head with
$u_{h,1}=v_h/\norm{v_h}$. The discriminant of the characteristic
polynomial of $S$ vanishes exactly when an eigenvalue is repeated. It is
a polynomial in the entries of the $a_i$, so it suffices to exhibit one
choice with distinct eigenvalues. Index the $d$ basis vectors by distinct
integers $m(h,k)\in\{1,\ldots,d\}$ and set $c_{h,k}=8^{m(h,k)}$.
For each basis vector choose $a_{h,k}\in U_h$ such that
\[
W_h a_{h,k}=\sqrt{c_{h,k}}\,u_{h,k}/\norm{v_h}.
\]
This choice exists because $W_h$ is invertible on $U_h$. All other score
blocks send $a_{h,k}$ to zero.
For $k=1$, the matrix $M(a_{h,1})^2$ contributes $4c_{h,1}u_{h,1}u_{h,1}\T$ to $S$. For $k>1$, $M(a_{h,k})^2$ contributes $c_{h,k}$ times the sum of the two projectors onto the lines spanned by $u_{h,1}$ and $u_{h,k}$. Thus the eigenvalues on this head are
\[
4c_{h,1}+\sum_{k=2}^{d_h}c_{h,k},
\qquad c_{h,2},\ldots,c_{h,d_h}.
\]
All these numbers are distinct across the entire decomposition. In base
eight each first eigenvalue has digit four in a position unique to its
head, and every other eigenvalue has a single digit one. Thus the
discriminant is a nonzero polynomial, whose zero set has Gaussian
probability zero.

Every exact $M(a_i)$ preserves all the $U_h$. When $S$ has simple spectrum,
each column of $Q$ therefore lies in a single head. Condition on such a
$Q$ and consider one head in its eigenbasis. Write $v_k$ and $w_k$ for
the coordinates of $v_h$ and $W_hb$. In this block
$(Q\T M(b)Q)_{k\ell}=v_kw_\ell+w_kv_\ell$.
Choose $r$ with $v_r\ne0$. For every $\ell\ne r$, the entry at
$(r,\ell)$ is a nonzero linear functional of $w$, since its coefficient
of $w_\ell$ is $v_r$. The conditional law of $w$ has a density on $U_h$
by independence of $b$ and surjectivity of $W_h|_{U_h}$. With probability
one all these finitely many edges are present. Each head is then connected
and all inter-head entries vanish by orthogonality. The output projectors
are the desired $P_h$.
\end{proof}

After splitting, Lemma~\ref{lem:direct-supp} recovers the parameters.
Given all $d$ dense coordinate matrices, forming $d$ linear combinations and squaring
them one at a time takes $O(d^4)$ arithmetic operations and $O(d^3)$
storage including the input. Diagonalization and graph construction add
$O(d^3)$ operations. For a head one computes $P_h M_j v_h$ without forming
$P_h M_j P_h$, so all head columns add at most $O(Hd^3)$ operations.
In finite precision the edge test uses a numerical threshold, and small
eigenvalue gaps can affect the computed eigenvectors. The larger benchmark
in Section~\ref{sec:experiments-supp} times an implementation that applies
the probe matrices to vectors and uses Gaussian sketches.
\subsection{Fewer Hessian Anchors and Scalar Queries}
\label{sec:compact-probes-supp}

Let $s=\sum_hv_h$. Use $a\in\R^d$ as the second token, called the anchor,
and $a+z$ as the first. The output $F_a(z)$ satisfies
\[
 M(a)=4\nabla^2 F_a(0)=\sum_h\big[(W_ha)v_h\T+v_h(W_ha)\T\big].
\]

\begin{proposition}
Under orthogonal support, nonzero values and invertible head blocks, choose
$q\ge\max_h d_h$ and draw the anchor matrix $A=[a_1\ \cdots\ a_q]$
from a law absolutely continuous on $\R^{d\times q}$. With probability one
the common commutant of $M(a_1),\ldots,M(a_q)$ is
$\spann\{P_1,\ldots,P_H\}$. These $q$ affine Hessian calls and $d$ repeated-token
values recover all merged parameters.
\end{proposition}

\begin{proof}
Let $E_h$ have orthonormal columns spanning $U_h$. The first $d_h$ columns
of $E_h\T A$ form a square matrix. Its determinant is a nonzero polynomial
in $A$, since taking the corresponding columns of $A$ to be $E_h$ makes
the determinant one. Hence the projected anchors span $U_h$ almost surely. Since $W_h$ is invertible on $U_h$, the vectors $W_ha_k$ also span $U_h$. By Lemma~\ref{lem:star-supp}, the associated matrices $(W_ha_k)v_h\T+v_h(W_ha_k)\T$ generate the algebra $\End(U_h)$ of all linear maps on this head.

Consider an off-diagonal block $T:U_h\to U_g$ of a commuting matrix.
Equation~\eqref{eq:block-intertwine-supp}, applied to the anchors, makes
$\ker T$ invariant under every linear map on $U_h$ and $\range(T)$ invariant
under every linear map on $U_g$. The only such subspaces are zero and the whole head. Hence a nonzero $T$ would be an isomorphism. It would make the restrictions of $M(a_1)$ to $U_h$ and $U_g$ similar, so they would have equal traces. On head $h$ the trace is $2(W_h\T v_h)\T a_1$.
The vectors $W_h\T v_h$ are nonzero and belong to mutually orthogonal
subspaces. For each pair of heads, equal traces would require $a_1$ to be orthogonal to the difference of these two vectors. This hyperplane has probability zero, so every off-diagonal block is zero almost surely. If all heads are one-dimensional, a single anchor suffices, including when $d=H=1$.

The deterministic spectral search recovers the projectors from this commutant. Projecting $s$ gives $v_h=P_hs$. Applying \eqref{eq:star-inverse-supp} to each projected matrix $P_h M(a_k)P_h$ gives $Y_h=[W_ha_1\ \cdots\ W_ha_q]$.
The projected anchor matrix $R_h=E_h\T A$ has full row rank. Its right
inverse $R_h^\dagger=R_h\T(R_hR_h\T)^{-1}$ gives
$W_h=Y_h R_h^\dagger E_h\T$, because $Y_h=W_hE_hR_h$ and $W_h=W_hE_hE_h\T$.
\end{proof}

To guarantee recovery with a fixed $q<d$, we need an upper bound on the largest head dimension. If $q<d_h$, select nonzero $b\in U_h$ perpendicular to every
$a_k$ and nonzero $u\in U_h$. The perturbation $W_h+\epsilon ub\T$
preserves all observed $W_ha_k$ and remains invertible on $U_h$ for
sufficiently small $\epsilon$. Hence the selected anchors and repeated-token
values cannot determine this unrestricted block.

For scalar queries, the sigmoid identity $\sgm(-t)=1-\sgm(t)$ gives
$F_a(z)-F_a(-z)=z\T s$. Thus $F_a(z)-(a+z/2)\T s$ is even and
vanishes at the origin. Obtain $\widehat s$ from the $d$ repeated-token
values, let $\delta>0$, and query $F_a(\delta u)$ once in each direction
\[
 \mathcal D=\{e_i:1\le i\le d\}\cup
 \{e_i+e_j:1\le i<j\le d\}.
\]
For an additive value oracle $\widetilde F$ with absolute error at most
$\tau$, put
\[
 b_a(u)=\frac{8}{\delta^2}
 \big[\widetilde F_a(\delta u)-(a+\delta u/2)\T\widehat s\big].
\]
Use $b_a(e_i)$ for the diagonal of $\widehat M(a)$ and
$[b_a(e_i+e_j)-b_a(e_i)-b_a(e_j)]/2$ for entry $(i,j)$.
The repeated-token responses also supply the center estimate
$a\T\widehat s$, with absolute error at most $\tau\|a\|_1$. Here
$\|\widehat s-s\|_\infty\le\tau$ and
$\|\widehat s-s\|_2\le\sqrt d\,\tau$.

Let $L_{4,a}=\sup_{\|z\|\le\sqrt2\delta}\|D^4 F_a(z)\|_{\rm op}$. The Taylor expansion of the even function $F_a(z)-(a+z/2)\T s$ along $z=\delta u$ has zero linear and cubic terms. Its quadratic term is $\delta^2 u\T M(a)u/8$. Consequently,
\begin{align*}
 |b_a(u)-u\T M(a)u|\le{}&
 \tfrac13 L_{4,a}\delta^2\|u\|^4\\
 &+8\tau\delta^{-2}(1+\|a+\delta u/2\|_1).
\end{align*}
Let $B_a$ be the maximum of the right-hand side over $\mathcal D$. Each diagonal entry has error at most $B_a$, and the three terms in each off-diagonal estimate give an error of at most $3B_a/2$. Thus $\|\widehat M(a)-M(a)\|_F\le 3dB_a/2$.
The query budget for $q$ anchors is
$d+q d(d+1)/2$. It is $d+d^2(d+1)/2$ for the deterministic coordinate
anchors. At $d=6$ the centered coordinate construction uses 438 scalar calls. Using the even part with all coordinate anchors takes 132 calls, and with $q=2$ random anchors it takes 48 when $\max_h d_h\le2$. At positive step size $\delta$, these scalar queries approximate the Hessians even with noiseless values. For $q$ probe matrices, the commutator error bound uses a factor of $\sqrt q$.
The random anchor projections can be ill-conditioned, so the exact
probability-one result gives no uniform noise guarantee.

We tested the reduced-query construction on 20 models for each
of the profiles $(1)$, $(1,1,1)$, $(2)$, $(2,2,2)$ and $(3,1,2)$.
The anchor coordinates were independent $\mathcal N(0,1/d)$ draws and
$q=\max_h d_h$. With analytic probe matrices, the estimated dimension of the commutant
gave the correct head count for all 100 models. For the 20 models with profile $(2,2,2)$,
the maximum relative score error across heads and runs was
$1.38\times10^{-12}$. In the scalar-query experiment on this profile, each run used 48 evaluations, set $\delta=10^{-2}$, and supplied $H$ to spectral clustering. We took the largest relative score error among the heads in each run. The median across runs was $1.9\times 10^{-5}$ both without added noise and with independent uniform value errors in $[-10^{-12},10^{-12}]$.

\section{Perturbation Theory and Finite Differences}
\label{sec:perturb-supp}

We bound how errors in the observed matrices affect the estimated commutant,
head projectors, and score matrices. We also give tests for identifying the
head count and the spectral clusters from noisy observations.

\subsection{Singular Values of the Commutator Operator}

For $M=(M_1,\ldots,M_d)$, define
\begin{equation}
\label{eq:L-supp}
\mathfrak L_M(A)=([A,M_1],\ldots,[A,M_d])
\end{equation}
where the input norm is Frobenius and the squared output norm sums the squared
Frobenius norms of all $d$ commutators. Order the singular values increasingly,
\begin{equation*}
0\leq\sigma_1(M)\leq\cdots\leq\sigma_{d^2}(M),
\end{equation*}
and let $r(M)=\dim\ker\mathfrak L_M$.

\begin{definition}
\label{def:gaps-supp}
If $r(M)<d^2$, its smallest positive singular value is
\begin{equation}
\label{eq:positive-gap-supp}
\gamma_{\mathrm{pos}}(M)=\sigma_{r(M)+1}(M);
\end{equation}
if $r(M)=d^2$, set $\gamma_{\mathrm{pos}}=+\infty$. For a target head count
$H<d^2$, define
\begin{equation}
\label{eq:target-gap-supp}
\gamma_H(M)=\sigma_{H+1}(M).
\end{equation}
Under Theorem~\ref{thm:splitting-supp}, $r(M)=H$. If
$\cK^\perp\neq\{0\}$, then $\gamma_{\mathrm{pos}}=\gamma_H$ and both equal
\begin{equation}
\label{eq:gamma-supp}
\gamma(M)=\inf_{\substack{A\in\cK^\perp\\\norm A_F=1}}
\norm{\mathfrak L_M(A)}_F,
\qquad \cK=\spann\{P_h\}.
\end{equation}
When $d=H=1$, there is only one singular value. We set $\gamma(M)=\gamma_{\mathrm{pos}}(M)=+\infty$.
\end{definition}

If $H<r(M)<d^2$, then $\gamma_H=0$ and
$\gamma_{\mathrm{pos}}=\sigma_{r(M)+1}>0$.

\subsection{Stability of the Estimated Commutant Subspace}

\begin{theorem}
\label{thm:subspace-stability-supp}
Assume \eqref{eq:exact-commutant-supp}, suppose $H$ is known, and let
\begin{equation*}
\max_j\norm{\widehat M_j-M_j}_F\leq\eta.
\end{equation*}
Let $\widehat\cK$ be the span of the right singular vectors for the $H$
smallest singular values of $\mathfrak L_{\widehat M}$, before any symmetrization.
If $4\sqrt d\,\eta<\gamma(M)$, these vectors span a unique subspace and
\begin{equation}
\label{eq:subspace-bound-supp}
\norm{\Pi_{\widehat\cK}-\Pi_\cK}_{\mathrm{op}}
\leq\frac{4\sqrt d\,\eta}{\gamma(M)}.
\end{equation}
\end{theorem}

\begin{proof}
If $\cK^\perp=\{0\}$, then $d=H=1$ and both subspaces are the full
one-dimensional domain. Assume otherwise. Set
$E=\mathfrak L_{\widehat M}-\mathfrak L_M$ and
$\Delta_j=\widehat M_j-M_j$. For $\norm A_F=1$, we have
\begin{align*}
\norm{E(A)}_F^2
&=\sum_{j=1}^d\norm{A\Delta_j-\Delta_jA}_F^2\\
&\leq\sum_{j=1}^d
 \bigl(2\norm A_F\norm{\Delta_j}_{\mathrm{op}}\bigr)^2\\
&\leq4d\eta^2.
\end{align*}
Thus $\norm E_{\mathrm{op}}\leq\varepsilon:=2\sqrt d\eta$.

Because $\mathfrak L_M$ vanishes on the $H$-dimensional space $\cK$, the
minimax characterization of singular values gives
\begin{equation}
\label{eq:sigma-H-upper-supp}
\sigma_H(\mathfrak L_{\widehat M})\leq\varepsilon.
\end{equation}
The next exact singular value is $\gamma(M)$, so Weyl's inequality gives
\begin{equation}
\label{eq:sigma-Hplus-lower-supp}
\sigma_{H+1}(\mathfrak L_{\widehat M})
\geq\gamma(M)-\varepsilon.
\end{equation}
The hypothesis $2\varepsilon<\gamma$ gives $\gamma-\varepsilon>\varepsilon$.
Thus the $H$th observed singular value is strictly smaller than the next,
which uniquely determines the subspace for the first $H$ singular values.

For any $\widehat A\in\widehat\cK$,
\begin{equation*}
\norm{\mathfrak L_{\widehat M}(\widehat A)}_F
\leq\varepsilon\norm{\widehat A}_F.
\end{equation*}
Therefore
\begin{equation}
\label{eq:residual-exact-supp}
\norm{\mathfrak L_M(\widehat A)}_F
\leq2\varepsilon\norm{\widehat A}_F.
\end{equation}
Write $\widehat A=A_0+A_\perp$ with
$A_0\in\cK$ and $A_\perp\in\cK^\perp$. Since
$\mathfrak L_M(A_0)=0$, definition~\eqref{eq:gamma-supp} and
\eqref{eq:residual-exact-supp} give
\begin{equation*}
\gamma(M)\norm{A_\perp}_F
\leq2\varepsilon\norm{\widehat A}_F.
\end{equation*}
Taking the supremum over unit $\widehat A\in\widehat\cK$ bounds its
maximum distance to $\cK$ by $2\varepsilon/\gamma$. For subspaces of
equal dimension, this distance is the sine of the largest principal angle
and equals
$\norm{\Pi_{\widehat\cK}-\Pi_\cK}_{\mathrm{op}}$. Substituting
$\varepsilon=2\sqrt d\eta$ proves the result.
\end{proof}

\begin{corollary}
\label{cor:H-supp}
Assume \eqref{eq:exact-commutant-supp} and
$\max_j\norm{\widehat M_j-M_j}_F\le\eta$.
If $\underline\gamma\leq\gamma(M)$ is known and
$4\sqrt d\eta<\underline\gamma$, then, unless $d=H=1$, exactly $H$
singular values of $\mathfrak L_{\widehat M}$ lie below
$\underline\gamma/2$.
\end{corollary}

\begin{proof}
By \eqref{eq:sigma-H-upper-supp}, the first $H$ observed singular values are at most
$\varepsilon=2\sqrt d\eta<\underline\gamma/2$. When $d>1$,
\eqref{eq:sigma-Hplus-lower-supp} puts the next one at or above
$\gamma-\varepsilon\geq\underline\gamma-\varepsilon>\underline\gamma/2$.
For $d=1$ the support decomposition already gives $H=1$.
\end{proof}

\subsection{Determining the Head Count from Noisy Observations}

In the noiseless model, the repeated-token responses give $s=\sum_hv_h$.
Form $R=[M_1s\ \cdots\ M_ds]$. Its smallest singular value gives a lower
bound on the true commutator gap without using $H$. The noisy test below uses estimates of $R$ and $s$.

\begin{proposition}
\label{prop:observable-gap-supp}
Under the orthogonal support model, $R$ is invertible if and only if all
head values are nonzero and all supported score blocks are invertible.
Under these conditions,
\begin{equation}
\label{eq:observable-gap-supp}
\gamma(M)\ge\frac{\sigma_{\min}(R)}{\sqrt2\norm s}.
\end{equation}
\end{proposition}

\begin{proof}
For $x\in\R^d$, the component of $Rx=M(x)s$ in $U_h$ is
$(\norm{v_h}^2I+v_hv_h\T)W_hx$. The first factor is positive definite
on $U_h$ exactly when $v_h\ne0$, so this head block is invertible exactly
when $v_h\ne0$ and $W_h|_{U_h}$ is invertible. Put
$a=\min_h\norm{v_h}\sigma_{\min}(W_h|_{U_h})$.
Choose a head attaining this minimum and take a unit right singular vector
for the smallest singular value of its score block. Applying $R$ to this
vector and using $\norm{v_h}\le\norm s$ gives
$\sigma_{\min}(R)\le2\norm s\,a$.

We next bound $\gamma(M)$ from below by $\sqrt2a$. Within one head of dimension $n$,
choose coordinates with $v/\norm v=e_1$ and write
$S_i=e_ie_1\T+e_1e_i\T$. For a traceless block on this head, write
$A=\left(\begin{smallmatrix}t&b\T\\c&B\end{smallmatrix}\right)$. The term
$\norm{[A,S_1]}_F^2$ is $4(\norm b^2+\norm c^2)$. For $i>1$, the two
off-diagonal blocks of $[A,S_i]$ together contribute
$2\norm{B-tI}_F^2$ after summation in $i$. Since $\operatorname{tr}B=-t$,
$\norm{B-tI}_F^2=\norm B_F^2+(n+1)t^2$. Thus
$\sum_i\norm{[A,S_i]}_F^2\ge2\norm A_F^2$; for $n=1$ the traceless block
is zero.

Because $M(x)$ is linear in $x$, rotating the orthonormal probe basis
preserves the sum of squared residuals. Choose basis vectors within each head.
In a head with score block $W$, replacing the standard probes $e_i$ by
the columns $We_i$ multiplies the lower bound by at least
$\sigma_{\min}(W)^2$. This follows from
$\norm{TW}_F\ge\sigma_{\min}(W)\norm T_F$ for any matrix $T$ of compatible size.
Restoring $\norm v$ shows that each traceless diagonal block contributes at
least $2a^2\norm A_F^2$. For an off-diagonal block $A_{gh}$, probes in
$U_g$ give left multiplication and probes in $U_h$ give right multiplication.
The identity $\sum_i S_i^2=I+(n+2)e_1e_1\T$ shows that each family contributes
at least $a^2\norm{A_{gh}}_F^2$ by the same score-column bound.
A matrix in $\cK^\perp$ has traceless diagonal blocks. Summing all block
bounds yields $\norm{\mathfrak L_M(A)}_F^2\ge2a^2\norm A_F^2$, as required.
\end{proof}

\begin{corollary}
\label{cor:observable-count-supp}
Assume the orthogonal support model, $d>1$, and known bounds
$\max_j\norm{\widehat M_j-M_j}_F\le\eta$ and $\norm{\widetilde s-s}\le\nu$.
Form $\widehat R=[\widehat M_1\widetilde s\ \cdots\ \widehat M_d\widetilde s]$ and set
\begin{align*}
u&=\norm{\widetilde s}+\nu,\\
b_R&=\left(\sum_j(\eta u+\nu\norm{\widehat M_j}_{\mathrm{op}})^2\right)^{1/2}.
\end{align*}
If $u>0$, define $\gamma_{\rm low}=(\sigma_{\min}(\widehat R)-b_R)/ (\sqrt2 u)$.
When $\gamma_{\rm low}>4\sqrt d\eta$, the number of singular values of
$\mathfrak L_{\widehat M}$ below $\gamma_{\rm low}/2$ equals $H$.
If $u=0$ or the strict inequality fails, the test leaves the head count
undetermined. For $d=1$, $H=1$ by the nonzero-subspace assumption.
\end{corollary}

\begin{proof}
The $j$th column of $\widehat R-R$ is
$(\widehat M_j-M_j)s+\widehat M_j(\widetilde s-s)$, of norm at most
$\eta u+\nu\norm{\widehat M_j}_{\mathrm{op}}$. Hence
$\norm{\widehat R-R}_{\mathrm{op}}\le b_R$. When $\gamma_{\rm low}>4\sqrt d\eta$, this perturbation bound gives
$\sigma_{\min}(R)\ge\sigma_{\min}(\widehat R)-b_R>0$ by Weyl's inequality.
Proposition~\ref{prop:observable-gap-supp} now shows that each head value
is nonzero and each supported score block is invertible. Since $\norm s\le u$,
it also gives $\gamma(M)\ge\gamma_{\rm low}$. Corollary~\ref{cor:H-supp}
then justifies counting the singular values below the stated threshold.
\end{proof}

\subsection{Symmetry of the Estimated Singular Subspace}

\begin{lemma}
\label{lem:parity-supp}
If every $M_j$ is symmetric, then $\mathfrak L_M$ maps symmetric matrices to
skew-symmetric matrices and skew-symmetric matrices to symmetric matrices.
Consequently, $\mathfrak L_M^*\mathfrak L_M$ maps symmetric matrices to
symmetric matrices and skew-symmetric matrices to skew-symmetric matrices.
\end{lemma}

\begin{proof}
For $M\T=M$,
\begin{equation*}
[A,M]\T=M A\T-A\T M.
\end{equation*}
If $A\T=A$, this equals $-[A,M]$. If $A\T=-A$, it equals $[A,M]$.
Symmetric and skew-symmetric matrices are orthogonal in the Frobenius
inner product. Thus, for symmetric $S$ and skew-symmetric $K$,
\begin{equation*}
\ip{\mathfrak L_M(S)}{\mathfrak L_M(K)}=0,
\end{equation*}
which is equivalent to invariance of both subspaces under the normal operator.
\end{proof}

\begin{corollary}
\label{cor:parity-supp}
Suppose all $M_j$ and $\widehat M_j$ are symmetric and the hypotheses of
Theorem~\ref{thm:subspace-stability-supp} hold. Every matrix in the right
singular subspace for the $H$ smallest singular values of
$\mathfrak L_{\widehat M}$ is already symmetric.
\end{corollary}

\begin{proof}
The exact kernel $\cK$ consists of symmetric matrices and has dimension $H$.
Every matrix in $\cK$ of unit Frobenius norm has observed residual at most
$\varepsilon$. Every skew-symmetric matrix of unit Frobenius norm lies in $\cK^\perp$,
so its exact residual is at least $\gamma$ and its observed residual is at least
$\gamma-\varepsilon>\varepsilon$. By Lemma~\ref{lem:parity-supp}, the normal
operator preserves the symmetric and skew-symmetric subspaces separately.
The $H$ lowest singular values therefore come from the symmetric subspace.
\end{proof}

\subsection{Conditional Projector Stability}

\begin{corollary}
\label{cor:projector-supp}
Assume the hypotheses of Theorem~\ref{thm:subspace-stability-supp}. For $H=1$, $P_1=I$.
For $H\geq2$, choose $\widehat C\in\widehat\cK$ with $\norm{\widehat C}_F=1$.
Project it onto the true commutant and suppose the resulting head coefficients are distinct,
\begin{equation*}
C_\star=\Pi_\cK\widehat C=\sum_hc_hP_h,
\qquad
\Delta_C=\min_{g\neq h}\abs{c_g-c_h}>0.
\end{equation*}
Let $\delta_K=4\sqrt d\eta/\gamma(M)$. If
$\delta_K<\Delta_C/4$, symmetrize
$\widehat C_{\mathrm{sym}}=(\widehat C+\widehat C\T)/2$. The spectral
projector $\widehat P_h$ associated with the cluster around $c_h$ satisfies
\begin{equation}
\label{eq:projector-bound-supp}
\max_h\norm{\widehat P_h-P_h}_{\mathrm{op}}
\leq\frac{2\delta_K}{\Delta_C-2\delta_K}
\leq\frac{16\sqrt d\eta}{\gamma(M)\Delta_C}.
\end{equation}
\end{corollary}

\begin{proof}
Because $\widehat C\in\widehat\cK$ and has unit Frobenius norm,
\begin{align*}
\norm{\widehat C-C_\star}_F
&=\norm{(I-\Pi_\cK)\Pi_{\widehat\cK}\widehat C}_F\\
&\leq\norm{\Pi_{\widehat\cK}-\Pi_\cK}_{\mathrm{op}}
\leq\delta_K.
\end{align*}
The exact space $\cK$ contains only symmetric matrices. Orthogonal projection
onto the symmetric matrix subspace cannot increase Frobenius distance to
$C_\star$, so
\begin{equation}
\label{eq:C-distance-supp}
\norm{\widehat C_{\mathrm{sym}}-C_\star}_{\mathrm{op}}
\leq\norm{\widehat C_{\mathrm{sym}}-C_\star}_F
\leq\delta_K.
\end{equation}

Fix $h$ and let $r=\Delta_C/2$. The circle
$\Gamma_h=\{z\in\mathbb C:|z-c_h|=r\}$ is at distance at least $r$ from
the spectrum of $C_\star$. By \eqref{eq:C-distance-supp} and
$\delta_K<r$, the circle is at distance at least $r-\delta_K$ from the spectrum of
$\widehat C_{\mathrm{sym}}$. Integrating the two matrix resolvents around this circle
counterclockwise gives the projectors onto the enclosed eigenvalues,
\begin{align*}
P_h&=\frac1{2\pi i}\int_{\Gamma_h}(zI-C_\star)^{-1}\,dz,\\
\widehat P_h&=\frac1{2\pi i}\int_{\Gamma_h}
(zI-\widehat C_{\mathrm{sym}})^{-1}\,dz.
\end{align*}
The resolvent identity gives
\begin{align*}
&(zI-\widehat C_{\mathrm{sym}})^{-1}-(zI-C_\star)^{-1}\\
&\quad=(zI-\widehat C_{\mathrm{sym}})^{-1}
(\widehat C_{\mathrm{sym}}-C_\star)(zI-C_\star)^{-1}.
\end{align*}
The two resolvent norms are bounded by $(r-\delta_K)^{-1}$ and $r^{-1}$,
respectively, and the contour length is $2\pi r$. Therefore
\begin{equation*}
\norm{\widehat P_h-P_h}_{\mathrm{op}}
\leq\frac{\delta_K}{r-\delta_K}
=\frac{2\delta_K}{\Delta_C-2\delta_K}.
\end{equation*}
Since $\delta_K<\Delta_C/4$, the denominator is larger than
$\Delta_C/2$, so the first fraction is at most
$4\delta_K/\Delta_C=16\sqrt d\eta/(\gamma\Delta_C)$.
\end{proof}

\subsection{Identifying Head Clusters from Observed Eigenvalue Gaps}

Suppose $H$ is known and $D$ is a certified upper bound on
$\norm{\Pi_{\widehat\cK}-\Pi_\cK}_{\mathrm{op}}$. A certified lower bound
$\underline\gamma>4\sqrt d\eta$ on the true gap gives $D=4\sqrt d\eta/\underline\gamma$.
Corollary~\ref{cor:observable-count-supp} supplies one such bound when its test passes.
When $H<d^2$, Weyl's inequality gives another candidate from the observed spectrum,
$\underline\gamma=\sigma_{H+1}(\mathfrak L_{\widehat M})-2\sqrt d\eta$.
This candidate gives the stated $D$ when it too exceeds $4\sqrt d\eta$.
For $H=1$ the unique projector is $I$.

\begin{proposition}
\label{prop:observable-selector-supp}
Assume \eqref{eq:exact-commutant-supp} and $2\le H\le d$. For
$\widehat C\in\widehat\cK$ of unit Frobenius norm, sort the eigenvalues of its
symmetric part in increasing order. Let $G$ be the $(H-1)$st largest gap
between consecutive eigenvalues in that list. If $G>6D$, split the list at
the $H-1$ largest gaps. After matching the clusters to the heads, their spectral projectors satisfy
\begin{equation}
\label{eq:observable-projectors-supp}
\max_h\norm{\widehat P_h-P_h}_{\mathrm{op}}
\le \frac{2D}{G-4D}.
\end{equation}
If $D<1/[5(H-1)\sqrt d]$, a finite coefficient grid in a Frobenius-orthonormal basis of
$\widehat\cK$ contains a matrix whose observed gap satisfies $G>6D$.
\end{proposition}

\begin{proof}
Each ordered eigenvalue of the symmetric part of $\widehat C$ is within $D$
of the corresponding ordered eigenvalue of $C_\star=\Pi_\cK\widehat C$,
by the norm estimate in \eqref{eq:C-distance-supp} with $D$ in place of
$\delta_K$. If the observed gap between two consecutive eigenvalues exceeds $2D$,
the corresponding eigenvalues of $C_\star$ are distinct. Since $C_\star$
has at most $H$ distinct eigenvalues, the $H-1$ cuts identify every boundary
between consecutive head coefficients in sorted order. Their true minimum separation
satisfies $\Delta_C\ge G-2D>4D$. The contour estimate of
Corollary~\ref{cor:projector-supp} gives \eqref{eq:observable-projectors-supp}.

To prove that the grid search succeeds under the stated bound on $D$, first
normalize $\sum_h(2h-H-1)P_h$ to a matrix $C_0$ of unit Frobenius norm.
Its minimum separation between head coefficients is at least $g=2/[(H-1)\sqrt d]$, since its norm before
normalization is at most $(H-1)\sqrt d$. Projecting $C_0$ onto
$\widehat\cK$ changes it by at most $D$ in Frobenius norm, and normalizing
that nonzero projection changes it by at most another $D$. Symmetrization
preserves this error bound. Weyl's inequality now gives $G\ge g-4D>6D$ for
this candidate. Let $r=(g-10D)/4$ and $m=\lceil\sqrt H/r\rceil$. In a
Frobenius-orthonormal basis of $\widehat\cK$, round each coefficient to the
nearest point of $\{-1,-1+1/m,\ldots,1\}$. Rounding changes the coefficient
vector by at most $r/2$ in Euclidean norm. Since $r<1$, the rounded vector
is nonzero, and rescaling it to unit norm changes it by at most another $r/2$.
Each adjacent gap in the eigenvalues of the symmetric part changes by at
most $2r$, so $G\ge g-4D-2r>6D$ still holds. Testing every normalized
nonzero grid vector takes at most $(2m+1)^H$ trials.
\end{proof}

\subsection{Propagation to the Value and Score Parameters}

\begin{proposition}
\label{prop:parameter-errors-supp}
Consider a matched head with true and estimated orthogonal projectors $P$,
$\widehat P$, and put $p=\norm{\widehat P-P}_{\mathrm{op}}$. Suppose
$\norm{\widetilde s-s}\le\nu$ for $s=\sum_hv_h$, and write
$e=p\norm s+\nu$. Let $\widehat v=\widehat P\widetilde s$ and $v=Ps$.
Then $\norm{\widehat v-v}\le e$. Suppose $e<\norm v$ and every
$\widehat M_j$ has Frobenius error at most $\eta$. Estimating each score
column $w_j=We_j$ by the star inverse \eqref{eq:star-inverse-supp} gives
\begin{align}
b_j&=\eta+2p\norm{M_j}_F+2\norm{w_j}e,\nonumber\\
\norm{\widehat w_j-w_j}
&\le \frac{b_j}{\sqrt2(\norm v-e)},\nonumber\\
\norm{\widehat W-W}_F
&\le \frac{(\sum_j b_j^2)^{1/2}}{\sqrt2(\norm v-e)}.
\label{eq:parameter-errors-supp}
\end{align}
To bound $p$, use \eqref{eq:projector-bound-supp} or
\eqref{eq:observable-projectors-supp}. If this upper bound replaces $p$ in
$e$, the score-column and matrix bounds require the resulting $e<\norm v$.
\end{proposition}

\begin{proof}
Expand $\widehat v-v=\widehat P(\widetilde s-s)+(\widehat P-P)s$.
In the column estimator, replace $\widehat M_j$ by its symmetric part.
Since $M_j$ is symmetric, the Frobenius error stays at most $\eta$.
Write $S_j=PM_jP$ and $\widehat S_j=\widehat P\widehat M_j\widehat P$ using this
symmetrized estimate. Expanding the difference of the projected matrices gives
$\norm{\widehat S_j-S_j}_F\le\eta+2p\norm{M_j}_F$.
The map $T_u(w)=wu\T+uw\T$ satisfies
\[
\norm{T_u(w)}_F^2=2\norm u^2\norm w^2+2(u\T w)^2.
\]
For symmetric $S$, its adjoint is $T_u^*S=2Su$.
The normal equations for minimizing $\norm{T_u(w)-S}_F$ give exactly
the star inverse \eqref{eq:star-inverse-supp} with $v=u$.
Thus the inverse is $T_u^\dagger$, of norm at most
$1/(\sqrt2\norm u)$ when $u\ne0$.
Here $\norm{\widehat v}\ge\norm v-e>0$ and $S_j=T_v(w_j)$, so
\[
\norm{\widehat S_j-T_{\widehat v}(w_j)}_F
\le \eta+2p\norm{M_j}_F+2\norm{w_j}e.
\]
Applying $T_{\widehat v}^\dagger$ gives the column bound. Summing its
squares gives the matrix bound.
\end{proof}

\subsection{Finite Differences from Noisy Scalar Values}

Let $F_j(z)=f_{W,v,2}^{(H)}(X_j(z))$. Suppose each scalar query returns
$\widetilde F_j(z)=F_j(z)+\xi_j(z)$ with $|\xi_j(z)|\leq\tau$.
For a step size $\delta>0$ and coordinate $a\in[d]$, estimate the diagonal
Hessian entry by the centered second difference
\begin{equation}
\label{eq:diag-stencil-supp}
(\widehat H_j)_{aa}
=\frac{\widetilde F_j(\delta e_a)-2\widetilde F_j(0)
+\widetilde F_j(-\delta e_a)}{\delta^2},
\end{equation}
and for $a<b$ define
\begin{align}
\label{eq:mixed-stencil-supp}
(\widehat H_j)_{ab}
=\frac1{4\delta^2}\bigl(&\widetilde F_j(\delta e_a+\delta e_b)
-\widetilde F_j(\delta e_a-\delta e_b)\nonumber\\
&-\widetilde F_j(-\delta e_a+\delta e_b)
+\widetilde F_j(-\delta e_a-\delta e_b)\bigr),
\end{align}
and copy this value to entry $(b,a)$. Scale the Hessian estimate to obtain the matrix used for recovery,
\begin{equation}
\label{eq:factor-four-supp}
\widehat M_j=4\widehat H_j.
\end{equation}

\begin{proposition}
\label{prop:fd-supp}
Let
\begin{equation}
\label{eq:L4-def-supp}
L_4=\max_{j\in[d]}\sup_{\norm z\leq\sqrt2\delta}
\norm{D^4F_j(z)}_{\mathrm{op}}.
\end{equation}
Computing all $d$ matrix estimates requires
\begin{equation}
\label{eq:fd-count-supp}
d\left(1+2d+4\binom d2\right)=2d^3+d
\end{equation}
scalar values, and
\begin{equation}
\label{eq:fd-explicit-bound-supp}
\max_j\norm{\widehat M_j-M_j}_F
\leq d\left(\frac23L_4\delta^2+16\tau\delta^{-2}\right).
\end{equation}
Reusing the $d$ responses at $z=0$ gives an estimate of $v_\Sigma$ with Euclidean error at most $\sqrt d\,\tau$.
\end{proposition}

\begin{proof}
For one $j$, the distinct stencil points are the center, two points for each of
$d$ diagonal entries, and four for each of $\binom d2$ mixed entries. This is
$2d^2+1$ values and proves \eqref{eq:fd-count-supp}.

For a diagonal entry, the centered second difference gives the exact
second derivative at zero of the cubic Taylor polynomial. The two fourth-order remainders each have
absolute value at most $L_4\delta^4/4!$, so the Hessian-entry truncation error
is at most $L_4\delta^2/12$. For a mixed entry, expand to third order
at zero and evaluate the expansion at the four stencil points. In the signed
sum, every monomial of degree at most three cancels except the desired
$z_az_b$ term. Each point has norm $\sqrt2\delta$, so each remainder is at
most
$L_4(\sqrt2\delta)^4/4!=L_4\delta^4/6$. After summing four remainders and
dividing by $4\delta^2$, the Hessian-entry truncation error is at most
$L_4\delta^2/6$.

For a diagonal entry, the query errors satisfy
$\abs{\xi_+-2\xi_0+\xi_-}\leq4\tau$, so they contribute at most
$4\tau\delta^{-2}$ to the estimated Hessian entry. For a mixed entry, the
signed sum of the four errors has absolute value at most $4\tau$, giving
$\tau\delta^{-2}$ for the Hessian entry. Multiplying by four in
\eqref{eq:factor-four-supp} gives the following bound for each entry of $\widehat M_j-M_j$,
\begin{equation*}
\frac23L_4\delta^2+16\tau\delta^{-2}.
\end{equation*}
A $d\times d$ matrix whose entries have magnitude at most $b$ has Frobenius
norm at most $db$, proving \eqref{eq:fd-explicit-bound-supp}.
Finally, $X_j(0)$ repeats $e_j$, so
$F_j(0)=e_j\T v_\Sigma$ by Lemma~\ref{lem:repeated-token-supp}. Using each center response as a coordinate estimate gives vector error
at most
$\sqrt d\tau$ under the stated scalar-noise bound.
\end{proof}

\begin{remark}
With noiseless queries, the unscaled stencil converges to $\nabla^2F_j(0)=M_j/4$.
Using that stencil directly as $\widehat M_j$ therefore leaves a nonzero
error for each $M_j\ne0$,
\begin{equation*}
\lim_{\delta\to0}\norm{\widehat M_j-M_j}_F
=\tfrac34\norm{M_j}_F>0,
\end{equation*}
while multiplying the stencil by four as in \eqref{eq:factor-four-supp} gives the correct noiseless limit $M_j$.
\end{remark}

\begin{proposition}
\label{prop:L4-supp}
If
$\max_h\norm{W_h}_{\mathrm{op}}\leq B_W$,
$\sum_h\norm{v_h}\leq B_v$, and $\norm z\leq R$, then
\begin{equation}
\label{eq:L4-supp}
\norm{D^4F_j(z)}_{\mathrm{op}}
\leq C_\sgm B_v(B_W^3+RB_W^4)
\end{equation}
for a universal constant depending only on global bounds for the third and
fourth sigmoid derivatives.
\end{proposition}

\begin{proof}
The constant term in \eqref{eq:F-form-supp} has zero fourth derivative. For
one summand $\phi(z)=\sgm(w\T z)(v\T z)$, the product rule gives, on unit
directions $u_1,\ldots,u_4$,
\begin{align*}
&D^4\phi(z)[u_1,\ldots,u_4]\\
&\quad=(v\T z)\sgm^{(4)}(w\T z)
       \prod_{r=1}^4(w\T u_r)\\
&\qquad\quad+\sgm^{(3)}(w\T z)
       \sum_{r=1}^4(v\T u_r)\prod_{s\neq r}(w\T u_s).
\end{align*}
Let $C_3$ and $C_4$ bound the absolute third and fourth sigmoid derivatives
on the real line. Then the absolute fourth directional derivative is at most
\begin{equation*}
C_4R\norm v\norm w^4+4C_3\norm v\norm w^3.
\end{equation*}
Here $w=W_he_j$, so $\norm w\leq B_W$. Summing over heads and using
$\sum_h\norm{v_h}\leq B_v$ proves the claim.
\end{proof}

To choose the step size, fix $R>0$ and a bound $L>0$ on the fourth
derivatives for $\norm z\le R$. Both are independent of the step size. For $\tau>0$, the bound
$d(2L\delta^2/3+16\tau\delta^{-2})$ is minimized at
$\delta=(24\tau/L)^{1/4}$. If $\sqrt2\delta\le R$, the resulting matrix
error bound is $8d\sqrt{2L\tau/3}$. Otherwise, use $R/\sqrt2$, which
minimizes the bound among steps whose stencil points lie in the stated ball.
For example, adding the same constant to every response cancels in both
Hessian stencils. The center responses still estimate $s=v_\Sigma$ with
Euclidean error at most $\sqrt d\tau$, so Proposition~\ref{prop:parameter-errors-supp}
applies with $\nu=\sqrt d\tau$ when its other hypotheses hold.

\subsection{Refinement by Spectral Cuts of a Basis}
\label{sec:refinement-supp}

This method diagonalizes the symmetric parts of the matrices in an
orthonormal basis of $\widehat\cK$. A split in one matrix's sorted spectrum
can separate two groups of heads. Combining splits from several basis
matrices can then identify the individual heads.

\begin{proposition}
\label{prop:bounded-refinement-supp}
Assume \eqref{eq:exact-commutant-supp}. Let $2\le H\le d$ be known and let
$\rho$ bound $\norm{\Pi_{\widehat\cK}-\Pi_\cK}_{\mathrm{op}}$. Set
\[
 T=\frac{1}{(H-1)\sqrt{dH}},\qquad e=\frac{\rho}{T-\rho}.
\]
If $\rho<T$ and $He<1/4$, the algorithm below returns projectors
$\widetilde P_h$ whose ranks match the true head dimensions, up to permutation, and
\begin{equation}
\label{eq:basis-cut-supp}
 \max_h\norm{\widetilde P_h-P_h}_{\mathrm{op}}
 \le \beta:=\frac{(H-1)\rho}{T-H\rho}.
\end{equation}
Each $\widetilde P_h$ is an orthogonal projector, but different estimates
may have ranges that are not mutually orthogonal. The rounding step below makes their ranges
mutually orthogonal and bounds the additional error from the observed change.
For $H=1$, return $I$.
\end{proposition}

Take any Frobenius-orthonormal basis $B_1,\ldots,B_H$ of $\widehat\cK$.
Diagonalize $B_k^{\rm s}=(B_k+B_k\T)/2$ for each $k$. Whenever two consecutive
eigenvalues differ by more than $T$, form the projector onto the eigenspaces
below the gap. Call each such projector a candidate cut. Start with a single group of dimension $d$.
For retained cuts $\widehat Q_1,\ldots,\widehat Q_l$, let the bit $b_i$ specify membership
in the range of the corresponding exact cut $(b_i=1)$ or its orthogonal complement $(b_i=0)$. For each pattern $b$, form
\begin{equation}
\label{eq:cut-sum-supp}
 \widehat A_b=\sum_{i:b_i=0}\widehat Q_i+
               \sum_{i:b_i=1}(I-\widehat Q_i).
\end{equation}
Count the eigenvalues of $\widehat A_b$ below $1/2$ to estimate the group's
dimension. To test a new cut, append first a zero and then a one to every
current pattern of positive estimated dimension. Retain the cut only if it
increases the number of such groups. At $H$ groups, return for each final
pattern the projector $\widetilde P_h$ onto the eigenspaces of $\widehat A_b$ below $1/2$.

\begin{proof}
Put $C_k=\Pi_\cK B_k$. Then
$\norm{B_k^{\rm s}-C_k}_{\mathrm{op}}\le\rho$ as in
\eqref{eq:C-distance-supp}. We first bound the error of a single cut relative to the
projector onto a sum of true head subspaces. Let $s_i<s_{i+1}$ be adjacent observed
eigenvalues with $G_i=s_{i+1}-s_i>T$. Since $\rho<T/(4H+1)$, the corresponding
ordered eigenvalues of $C_k$ are separated by at least $G_i-2\rho>0$.
Let $Q$ and $\widehat Q$ project onto the eigenspaces for the $i$ smallest
eigenvalues of $C_k$ and $B_k^{\rm s}$, respectively. If $U$ spans the
exact upper eigenspace and $V$ the observed lower one, use orthonormal
eigenvector columns and write $X=U\T V$. For their diagonal eigenvalue
matrices $L$ and $J$,
\[
 LX-XJ=U\T(C_k-B_k^{\rm s})V.
\]
The right-hand side has operator norm at most $\rho$. Weyl's inequality gives
$\lambda_{\min}(L)-\lambda_{\max}(J)\ge G_i-\rho$. To use this separation, consider
the Sylvester equation $LX-XJ=Y$ with $q=\lambda_{\min}(L)-\lambda_{\max}(J)>0$.
Integrating $e^{-tL}Ye^{tJ}$ over $t\ge0$ gives $X$, so
$\norm X_{\rm op}\le\norm Y_{\rm op}/q$. Because the two lower eigenspaces have
equal dimensions, their projector distance is $\norm X_{\rm op}$. Thus
$\norm{Q-\widehat Q}_{\rm op}\le\rho/(G_i-\rho)\le e$.

Next consider distinct heads $h,g$ with dimensions $d_h,d_g$. Write
$c_{k,h}$ for the scalar of $C_k$ on head $h$. With
$Z=P_h/d_h-P_g/d_g\in\cK$,
\[
 \sum_k(c_{k,h}-c_{k,g})^2
 =\norm{\Pi_{\widehat\cK}Z}_F^2
 \ge (1-\rho)^2(1/d_h+1/d_g).
\]
Since $d_h+d_g\le d$, we have $1/d_h+1/d_g\ge4/d$. At least one basis index $k$
therefore satisfies $|c_{k,h}-c_{k,g}|\ge 2(1-\rho)/\sqrt{dH}$.
At most $H-1$ positive gaps in the sorted spectrum of $C_k$ lie between these
coefficients, so at least one has size $2(1-\rho)T$ or more. The corresponding observed
gap is at least $2(1-\rho)T-2\rho>T$ because $T\le1/2$ and $\rho<T/(4H+1)\le T/9$.
Thus for every pair of true heads there is a candidate cut whose exact
projector includes one head and excludes the other.

Define $A_b$ by replacing each estimated projector in \eqref{eq:cut-sum-supp}
with the corresponding exact projector $Q_i$. On each true head, $A_b$ counts
the bits in which that head disagrees with $b$. Its kernel is therefore the sum of the
head subspaces matching every bit, and its positive eigenvalues are at least one.
With $l$ cuts, $\norm{\widehat A_b-A_b}_{\mathrm{op}}\le le$. At most $H$ cuts
are tested together and $le<1/4$. Thus counting eigenvalues below $1/2$ gives
the true group dimension, including zero for an empty group. A discarded cut assigns the same bit to all heads in each current group,
so it cannot split any subgroup formed later. Since the candidate cuts
distinguish every pair of heads, at most $H-1$ retained cuts suffice to
reach $H$ groups. There are at most
$H(d-1)$ candidates, and one need test only the two extensions of each
current nonempty pattern.

For a final nonempty pattern, the observed eigenvalues below $1/2$ are at most
$le$, and all positive eigenvalues of the exact $A_b$ are at least one.
The two spectra used in the Sylvester bound are therefore separated by at least $1-le$.
This gives projector error at most $le/(1-le)$. Taking $l\le H-1$ yields \eqref{eq:basis-cut-supp}.
\end{proof}

For optional rounding, concatenate orthonormal bases of the final groups
as the columns of a square matrix $Y$. Compute a full singular value
decomposition $Y=L\Sigma R\T$ and set $O=LR\T$. The corresponding column
groups of $O$ define mutually orthogonal projectors $P_h^{\rm r}$. Their
errors are at most
$\beta+\max_h\norm{P_h^{\rm r}-\widetilde P_h}_{\rm op}$.
The second term is the observed change in the projectors caused by rounding.

\section{Computational Experiments}
\label{sec:experiments-supp}

The archive includes the model generators, experiment scripts, random seeds, per-run results, and summaries.

\subsection{Common Setup and Metrics}

To generate a teacher with a given set of head dimensions, we take the QR factorization of a Gaussian matrix. We group the columns of its orthogonal factor into bases $E_h$ for the head subspaces $U_h$. For each head we draw independent orthogonal matrices $L_h,R_h$, form the score block $B_h=L_h\operatorname{diag}(s_h)R_h\T$, and set $W_h=E_hB_hE_h\T$. We draw a nonzero value vector in $U_h$.

We compute the scaled probe Hessians $M_j=4\nabla^2 F_j(0)$ analytically using Lemma~\ref{lem:hessian-supp}. With column-major vectorization, we stack one block per matrix $M_j$ to represent the commutator operator. The $j$th block is
\begin{equation}
\label{eq:kronecker-supp}
M_j\T\otimes I-I\otimes M_j.
\end{equation}
To evaluate recovery, we use the Hungarian algorithm to match estimated and true head projectors by maximum total normalized overlap. For each run we take the maximum over matched heads separately for projector error, relative value-vector error and relative score-matrix error,
\begin{align*}
&\max_h\norm{\widehat P_h-P_h}_{\mathrm{op}},\\
&\max_h\frac{\norm{\widehat v_h-v_h}}{\norm{v_h}},
\qquad
\max_h\frac{\norm{\widehat W_h-W_h}_F}{\norm{W_h}_F}.
\end{align*}
For noisy Hessians, we measure the distance between the estimated and true commutant subspaces by $\norm{\Pi_{\widehat\cK}-\Pi_\cK}_{\mathrm{op}}$. Unless stated otherwise, curves show medians and interquartile ranges across 40 model seeds.

\subsection{Exact Recovery and Hessian Ranks}

We estimate $H$ by counting the commutator singular values at or below $10^{-9}\max(1,\sigma_{\max})$. We also treat a recovered value vector as zero when $\norm{\widehat v_h}^2\le10^{-24}$. Both tests have an absolute threshold, so rescaling the parameters can change their outcome. Across the 200 simulated models, every head count was correct and every reconstruction error was below $10^{-8}$.

\begin{table*}[t]
\centering
\small
\begin{tabular}{rcrrrrrrr}
\toprule
$d$ & profile & succ. & median $P$ & median $v$ & median $W$ & median total & max. total & sec.\\
\midrule
4  & 2-2       & 40/40 & 0.859 & 0.619 & 0.675 & 8.94e-16 & 4.02e-15 & 0.00081\\
6  & 2-2-2     & 40/40 & 1.380 & 1.272 & 1.331 & 1.55e-15 & 1.15e-14 & 0.00162\\
8  & 3-3-2     & 40/40 & 1.965 & 1.922 & 1.822 & 2.17e-15 & 7.83e-13 & 0.00499\\
10 & 4-3-3     & 40/40 & 2.384 & 1.804 & 1.947 & 2.59e-15 & 1.52e-13 & 0.01196\\
12 & 3-3-3-3   & 40/40 & 3.662 & 3.191 & 3.354 & 4.18e-15 & 2.46e-13 & 0.02652\\
\bottomrule
\end{tabular}
\caption{Recovery errors and running times for the five head-dimension profiles. The three component medians are in units of $10^{-15}$. Total error is the maximum of the three errors within each run. The last column gives median recovery time in seconds.}
\label{tab:exact-supp}
\end{table*}

We computed the ranks of 1,200 random Hessian matrices for profiles $(2,2)$, $(2,2,2)$, $(3,3,2)$, and $(3,3,3,3)$, and also checked the matrix in Example~\ref{ex:rank-four-supp}. Every tested head block had rank at most two, as Proposition~\ref{prop:rank-supp} predicts. Every full random matrix had rank greater than two. The largest ranks for the four profiles were $4,6,6,8$, respectively.

\begin{table}[t]
\centering
\small
\begin{tabular}{lrrrr}
\toprule
profile & count & full & block & frac. $>2$\\
\midrule
2-2 & 160 & 4 & 2 & 1.00\\
2-2-2 & 240 & 6 & 2 & 1.00\\
3-3-2 & 320 & 6 & 2 & 1.00\\
3-3-3-3 & 480 & 8 & 2 & 1.00\\
explicit 2-2 & 1 & 4 & 2 & 1.00\\
\bottomrule
\end{tabular}
\caption{Largest observed ranks of the full Hessian and individual head blocks. The last column gives the fraction of full Hessians with rank greater than two.}
\label{tab:rank-supp}
\end{table}

\subsection{Direct Softmax Evaluation}

For each two-token sequence, we compute the logits of each head, use their softmax weights to average its values, and sum across heads. Across 40 independent models with $d=6,H=3$ and 20 random probe points per model, this direct evaluation differed from \eqref{eq:F-form-supp} by at most $4.4409\times10^{-16}$. At 800 additional random points, the largest discrepancy in the repeated-token identity was $8.8818\times10^{-16}$. At every probe center, the computed value equaled the corresponding coordinate of $v_\Sigma$.

We tested the same four step sizes on each of the 40 models, giving 160 model--step pairs. A log--log fit of median scaled error against step size over these four points gave a slope of $1.999762$ and $R^2=0.999999993$. At $\delta=0.003$, the median relative error of the unscaled stencil was $0.7500001$, close to its limiting value of $3/4$.

\begin{table}[t]
\centering
\small
\begin{tabular}{rrr}
\toprule
$\delta$ & scaled error & unscaled rel. error\\
\midrule
$10^{-1}$ & $1.36\times10^{-3}$ & 0.75012\\
$3\times10^{-2}$ & $1.22\times10^{-4}$ & 0.75001\\
$10^{-2}$ & $1.36\times10^{-5}$ & 0.750001\\
$3\times10^{-3}$ & $1.22\times10^{-6}$ & 0.7500001\\
\bottomrule
\end{tabular}
\caption{Median errors across 40 models. The scaled error is $\max_j\|\widehat M_j-M_j\|_F$.
The unscaled error is $\max_j\|\widehat M_j/4-M_j\|_F$ divided by $\max_j\|M_j\|_F$.}
\label{tab:oracle-supp}
\end{table}

\subsection{Recovery from Noisy Hessians with Known Cluster Centers}

For models with $d=9$, $H=3$, and profile $(3,3,3)$, we add independent symmetric Gaussian noise to each $M_j$, rescaling each noise matrix to Frobenius norm $\eta$ for $\eta\in\{10^{-10},\ldots,10^{-3}\}$. We estimate the commutant using the $H$ right singular vectors with the smallest singular values of the noisy commutator. We measure its subspace error before and after symmetrizing and reorthonormalizing the basis matrices.

On log--log axes, the median subspace error before symmetrization had slope $1.001406$ against $\eta$ ($R^2=0.99996397$). Across 320 runs the largest ratio of this error to $4\sqrt d\eta/\gamma$ was $0.04494$. Using the true gap $\gamma(M)$ to set the threshold in Corollary~\ref{cor:H-supp} gave the correct $H$ in every run. For the original basis matrices, the root mean square of the Frobenius norms of their skew-symmetric parts was below $4.30\times10^{-15}$. Symmetrization changed the subspace projector by less than $7.82\times10^{-15}$ in operator norm, consistent with Corollary~\ref{cor:parity-supp}.

To test Corollary~\ref{cor:projector-supp}, we form a weighted sum of the true head projectors with equally spaced weights. We project this matrix into the estimated commutant, normalize it, and use the true projectors again to locate the spectral cluster centers. The gap condition held in all 320 runs. The median projector error had log--log slope $0.998779$ against $\eta$ ($R^2=0.99998725$). The largest ratio of projector error to the contour bound was $0.00723$. With the exact $v_\Sigma$ supplied for parameter recovery, the corresponding slopes for value and score errors were $1.01155$ and $1.00071$.

\begin{figure}[t]
\centering
\includegraphics[width=\columnwidth]{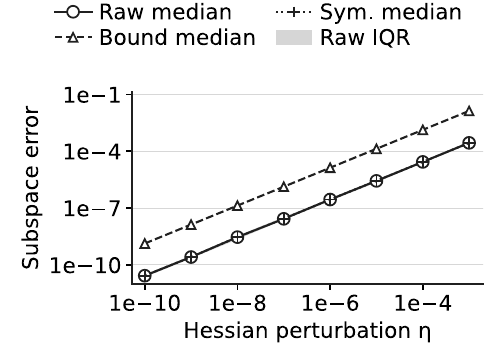}
\caption{Commutant subspace error before and after symmetrizing the estimated basis, with the deterministic upper bound.}
\label{fig:noise-supp}
\end{figure}

\begin{table}[t]
\centering
\begin{tabular}{rrrrr}
\toprule
$\eta$ & raw subsp. & bound & projector & score\\
\midrule
$10^{-8}$ & 2.90e-09 & 1.33e-07 & 2.26e-09 & 4.27e-09\\
$10^{-6}$ & 2.80e-07 & 1.33e-05 & 2.26e-07 & 4.46e-07\\
$10^{-4}$ & 2.71e-05 & 1.33e-03 & 2.18e-05 & 4.65e-05\\
$10^{-3}$ & 2.74e-04 & 1.33e-02 & 2.15e-04 & 4.52e-04\\
\bottomrule
\end{tabular}
\caption{Medians at four Hessian noise levels. The score column gives relative error when the true projectors are used to locate the clusters.}
\label{tab:noise-supp}
\end{table}

\subsection{Controlled Loss of Excitation and the Two Gaps}

We use two four-dimensional heads. In the coordinates of the first head, we set $B_1=\operatorname{diag}(1,1,1,s_{\min})$ and $v_1=e_1$. The second head has a randomly generated full-rank score block. For $s_{\min}>0$, the exact commutator nullity is $H=2$, so $\gamma_H=\gamma_{\mathrm{pos}}$. Over $s_{\min}\in[10^{-8},10^{-1}]$, the log--log fit of the target gap against $s_{\min}$ had slope $0.999959$ ($R^2=0.999999997$). At $s_{\min}=0$, the first head no longer responds in its fourth direction. The nullity rises to three, so $\gamma_H=\sigma_3=0$. The smallest positive singular value is then $\sigma_4$, with median $0.872159$ across 40 models.

\begin{figure}[t]
\centering
\includegraphics[width=\columnwidth]{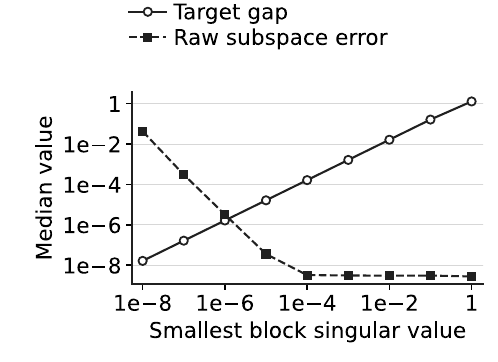}
\caption{Target gap as the first head loses excitation in one direction. The plotted gap $\gamma_H=\sigma_{H+1}$ equals the smallest positive singular value while the commutator nullity is $H$.}
\label{fig:conditioning-supp}
\end{figure}

\begin{table}[t]
\centering
\small
\begin{tabular}{rrrrr}
\toprule
$s_{\min}$ & $\gamma_H$ & $\gamma_{\mathrm{pos}}$ & null. & raw err.\\
\midrule
$1$ & 1.286 & 1.286 & 2 & 2.75e-09\\
$10^{-2}$ & 1.633e-02 & 1.633e-02 & 2 & 3.02e-09\\
$10^{-4}$ & 1.633e-04 & 1.633e-04 & 2 & 3.23e-09\\
$10^{-6}$ & 1.633e-06 & 1.633e-06 & 2 & 3.24e-06\\
$10^{-8}$ & 1.633e-08 & 1.633e-08 & 2 & 4.27e-02\\
$0$ & 0 & 0.8722 & 3 & --\\
\bottomrule
\end{tabular}
\caption{Medians as $s_{\min}$ decreases to zero. In the last row, $\gamma_H=0$ while $\gamma_{\mathrm{pos}}>0$.}
\label{tab:conditioning-supp}
\end{table}

\subsection{Finite-Difference Scaling}

For one model with $d=6$, $H=3$, we tested 20 steps equally spaced in $\log_{10}\delta$ from $-5$ to $-0.3$. At each positive noise level $\tau\in\{10^{-12},10^{-10},10^{-8},10^{-6}\}$ we used 20 draws of bounded uniform noise per step. We evaluated all scalar outputs with the batched softmax routine. With $\tau=0$, the log--log fit of error against step size over $10^{-3}\le\delta\le0.15$ gave a slope of $1.999910$. At each positive $\tau$ we selected the grid point with the smallest median error. Across the four noise levels this error had log--log slope $0.498820$ against $\tau$. Each hundredfold increase in $\tau$ moved the minimizing step up two grid points, giving a step-size slope of $4.7/19=0.247368\ldots$ and $R^2=1$ on this grid.

\begin{figure}[t]
\centering
\includegraphics[width=\columnwidth]{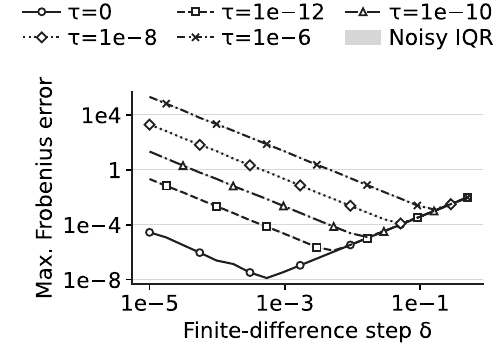}
\caption{Finite-difference error versus step size at five scalar-noise levels.}
\label{fig:fd-supp}
\end{figure}

\begin{table}[t]
\centering
\small
\begin{tabular}{lrrr}
\toprule
Diagnostic & ref. & fit & $R^2$\\
\midrule
$\eta\to\widehat\cK$ & 1 & 1.001406 & 0.999964\\
$\eta\to\widehat P$ & 1 & 0.998779 & 0.999987\\
$\eta\to\widehat W$ & 1 & 1.000707 & 0.999962\\
$s_{\min}\to\gamma_H$ & 1 & 0.999959 & $>0.99999999$\\
FD truncation & 2 & 1.999910 & $>0.99999999$\\
FD optimal step & 0.25 & 0.247368 & 1.000000\\
FD optimum error & 0.50 & 0.498820 & 0.999922\\
\bottomrule
\end{tabular}
\caption{Reference and fitted exponents for the log--log comparisons. The last two rows use the step with the smallest observed median error on the finite-difference grid.}
\label{tab:scaling-supp}
\end{table}

\subsection{Moment-Curve Search and Symbolic Checks}

For each $H=2,\ldots,6$, we sample 400 invertible integer coefficient matrices with entries in $\{-3,\ldots,3\}$. Each row gives the coefficients of the polynomial for one head's scalar along the moment curve. The longest search reached the root-count bound for $H=2$ and used fewer candidates than the bound for $H=3,\ldots,6$.

\begin{table}[t]
\centering
\small
\begin{tabular}{rrrrrr}
\toprule
$H$ & runs & median & 95\% & max. & bound\\
\midrule
2 & 400 & 1.0 & 2.0 & 2 & 2\\
3 & 400 & 1.0 & 2.0 & 4 & 7\\
4 & 400 & 1.0 & 2.0 & 3 & 19\\
5 & 400 & 1.0 & 2.0 & 3 & 41\\
6 & 400 & 2.0 & 2.0 & 3 & 76\\
\bottomrule
\end{tabular}
\caption{First successful positive integer in the moment-curve search. The bound is $1+(H-1)\binom H2$.}
\label{tab:moment-supp}
\end{table}

Using exact arithmetic in SymPy, we checked the Hessian and repeated-token identities, the star inverse, the factor of four in the stencil, and the transpose identities for commutators with symmetric and skew-symmetric inputs. We also checked the rank-four and nonlinear-pullback counterexamples, the example where a singular head splits, and the change in nullity from two to three. We computed the centralizer dimensions for profiles $(1)$, $(1,1)$, $(2,1)$, $(2,2)$, $(3,1)$, $(1,1,1)$, and $(2,1,1)$.

The original experiments ran in 23.43 seconds on a Debian/Linux container with five visible logical CPU cores and no GPU. We used Python 3.13.5, NumPy 2.3.5, SciPy 1.17.0, pandas 2.2.3, Matplotlib 3.10.8, and SymPy 1.14.0.

\subsection{Gaussian Splitting at Larger Dimensions}
For each $d=16,32,64,128,256,512$ and $H=2,4,8$, we generated three independent teachers with equal head dimensions. As in the smaller models, we sampled score singular values and value-vector norms in $[0.5,1.5]$. Given $d$ independent Gaussian vectors $a_i$, we form $S=\sum_i M(a_i)^2$ and diagonalize it. In this eigenbasis, the entries of an independent $M(b)$ define a graph whose connected components give the estimated heads. The simulator uses the teacher factors to supply matrix--vector products. The solver receives these products and repeated-token values and infers the head count from the graph.

To estimate the range of $M(a_i)$, we first apply it to eight Gaussian test vectors (at most $d$). If the product has full column rank at relative threshold $10^{-11}$, we double the number of test vectors, up to $d$. We repeat until the product loses column rank or we reach $d$ vectors. For an orthonormal basis $Q$ of the range, $M(a_i)^2=(M(a_i)Q)(M(a_i)Q)^\top$. We connect two vertices when the corresponding entry of $M(b)$ exceeds $10^{-8}\|M(b)\|_F$ in absolute value. Table~\ref{tab:new-large-supp} gives median solver times with one BLAS thread. Timing includes the simulated matrix--vector products, forming $S$, finding the graph components, and recovering the parameters. It excludes generating the teacher, evaluating errors, and any cost of obtaining dense Hessians.

\begin{table}[t]
\centering\small
\begin{tabular}{rrrr}
\toprule
$d$ & $H=2$ & $H=4$ & $H=8$\\
\midrule
16&0.0011&0.0023&0.0024\\
32&0.0018&0.0040&0.0093\\
64&0.0040&0.0091&0.0236\\
128&0.0115&0.0239&0.0624\\
256&0.0483&0.0856&0.1972\\
512&0.1983&0.3675&0.8575\\
\bottomrule
\end{tabular}
\caption{Median time in seconds over three seeds per cell. Peak resident memory for the process running all 54 cases was 189~MiB (rounded up).}
\label{tab:new-large-supp}
\end{table}

All 54 runs returned the correct head count. Across all runs, the largest projector error was at most $5.19\times10^{-10}$, the largest relative value error at most $2.87\times10^{-12}$, and the largest relative score error at most $3.22\times10^{-11}$ (bounds rounded up).

\subsection{Certified Head Recovery and a Graph-Clustering Comparison}
We drew 20 models with head dimensions $(3,3,3)$ and score singular values in $[0.7,1.3]$. At each noise level we added independent symmetric noise of Frobenius norm $\eta$ to each scaled probe matrix $M_j$ and isotropic noise of Euclidean norm $\nu=\eta$ to the repeated-token value vector. We used Corollary~\ref{cor:observable-count-supp} to estimate the head count from the noisy measurements. When the test certified a count, we tightened the gap lower bound by subtracting $2\sqrt d\eta$ from the observed $(H+1)$st singular value. We drew and normalized 64 independent Gaussian coefficient vectors in the estimated $H$-dimensional subspace. We kept the candidate with the largest gap $G$ and returned its projectors only when $G>6D$, as required by Proposition~\ref{prop:observable-selector-supp}. We used the noisy repeated-token values to recover the parameters.

The graph-clustering comparison uses the same observations and inferred $H$. We diagonalize the Gaussian sum of squares. In that basis, the edge weight between two distinct coordinates is the sum, over the observed matrices, of their squared entries at that coordinate pair. We take the $H$ eigenvectors of the normalized graph Laplacian with smallest eigenvalues, normalize the rows of the resulting matrix, and cluster those rows using farthest-first initialization and Lloyd iterations. For both methods, we use the true parameters only to score the estimates. The certified estimator also returns error bounds.
\begin{table}[t]
\centering\small
\begin{tabular}{rrrrr}
\toprule
$\eta=\nu$ & count & proj. & cert. error & ref. error\\
\midrule
$10^{-8}$&20&20&$2.43\mathrm e{-9}$&$3.24\mathrm e{-8}$\\
$10^{-6}$&20&20&$2.33\mathrm e{-7}$&$2.47\mathrm e{-6}$\\
$10^{-4}$&20&20&$2.62\mathrm e{-5}$&$3.51\mathrm e{-4}$\\
$10^{-2}$&12&0&---&$2.97\mathrm e{-2}$\\
\bottomrule
\end{tabular}
\caption{The count and projector columns give the number of certified results among 20 models. For each method, the error column gives the median of the largest per-model projector errors among returned estimates. In the last row the graph method uses the 12 models with certified head counts.}
\label{tab:new-cert-supp}
\end{table}
All 72 certified counts were correct. For the 60 accepted sets of projectors, the largest ratio of error to the certified bound was below $0.00582$. At $\eta=10^{-2}$ the projector test accepted no estimates. The per-run data give projector, value and score errors for both methods.

\subsection{Parameter Recovery from Noisy Scalar Values}
We drew 15 two-head models in dimension four with score singular values in $[0.7,1]$ and value norms in $[0.8,1]$. We gave the solver the bounds $B_W=1$, $B_v=2$ and the scalar error budget $\tau$. Each run queried $2d^3+d=132$ scalar two-token outputs and reused the stencil centers for value recovery. We added uniform errors in $[-\tau/2,\tau/2]$ to allow for floating-point evaluation within the budget. We recomputed softmax at the ideal stencil points with 40-digit interval arithmetic. For all 7,920 observations, the absolute error was below $0.499894\tau$ at the corresponding noise level. For $\|z\|\le1$, the derivative bounds $|\sigma'''|\le1/4$ and $|\sigma^{(4)}|\le1/2$ allow the common upper bound $L_4=3$. We set $\delta=(24\tau/L_4)^{1/4}$. The count and separation tests used the finite-difference Frobenius error bound for the scaled matrices $M_j$ and $\nu=\sqrt d\tau$ for the reused center values.

Given a certified projector error bound $p$, set $e=p(\|\widetilde s\|+\nu)+\nu$. Using the residual estimate in the proof of Proposition~\ref{prop:parameter-errors-supp}, we bound the pseudoinverse norm by $1/(\sqrt2\|\widehat v_h\|)$ whenever the recovered value vector is nonzero, and use $\|w_j\|\le B_W$ and $\|M_j\|_F\le\|\widehat M_j\|_F+\eta$. These quantities give an absolute Frobenius error bound $B_h$ for the score matrix. If $\|\widehat W_h\|_F-B_h>0$, the relative error is at most $B_h/(\|\widehat W_h\|_F-B_h)$. Both the count test and this error calculation use only the measured scalar outputs and the stated bounds.

\begin{table}[t]
\centering\small
\begin{tabular}{rrrr}
\toprule
$\tau$ & finite rel. bound & rel. error & rel. bound\\
\midrule
$10^{-12}$ &15/15&$1.28\mathrm e{-6}$&0.00522\\
$10^{-10}$ &15/15&$1.00\mathrm e{-5}$&0.0556\\
$10^{-8}$  &15/15&$1.21\mathrm e{-4}$&1.58\\
$10^{-6}$  &0/15&---&---\\
\bottomrule
\end{tabular}
\caption{Recovery from scalar values. In each certified run we took the largest relative score error and the largest bound across heads. The last two columns give their medians.}
\label{tab:fd-certified}
\end{table}
The count and projector tests both passed in 45 runs. Every returned count was correct and every per-head error was within its bound. The largest ratio of relative score error to its bound was below $0.000326$. At $\tau=10^{-6}$ the count test returned no estimate in any of the 15 runs. At $\tau=10^{-8}$ the median relative score bound exceeded one despite the small median error.
\subsection{Recovery from Trained Students}
\label{sec:trained-toy-supp}
We trained students on outputs from synthetic teachers in dimension six with three two-dimensional heads. We measured both how closely each student fit its teacher and how accurately we could recover the student's fitted parameters. The orthogonal architecture used a common orthogonal basis, arbitrary $2\times2$ score blocks, and value vectors in their head subspaces. The general architecture used independent $6\times2$ left and right score factors for each head and unrestricted value vectors. We trained both student architectures on both teacher types. For each of three seeds, a student received 384 independent two-token sequences with standard Gaussian entries and the corresponding teacher outputs. We reserved 512 further sequences for evaluation. Separate random streams generated the teacher, sampled the tokens, and initialized the student. We minimized mean squared output error with analytic gradients and L-BFGS-B. For orthogonal students, we trained the common basis using a Cayley transform times an initial Haar basis. We retained all 12 fits, including the two that reached the 600-iteration cap.

In Table~\ref{tab:trained-toy-supp}, held-out error is the Euclidean norm of the student's prediction errors divided by the norm of the teacher outputs. For parameter recovery, we applied the algebraic learner to the analytic Hessian matrices $M$ and repeated-token outputs of each \emph{trained student}. We rebuilt $M^{\rm rec}$ from its recovered heads and computed the relative residual $\bigl(\sum_j\|M_j^{\rm rec}-M_j\|_F^2/\sum_j\|M_j\|_F^2\bigr)^{1/2}$. We inferred the commutant dimension using the threshold $10^{-9}\max\{1,\sigma_{\max}\}$. We used the true projectors only to match head labels when evaluating orthogonal students.

\begin{table}[t]
\centering
\begin{tabular}{llrr}
\toprule
Teacher & Student & Test error & Residual \\
\midrule
Orth. & Orth. & $2.68\times10^{-7}$ & $1.60\times10^{-15}$ \\
Orth. & General & $1.05\times10^{-6}$ & $0.624$ \\
General & Orth. & $0.331$ & $1.46\times10^{-15}$ \\
General    & General    & $0.153$ & $0.758$ \\
\bottomrule
\end{tabular}
\caption{Prediction error and pencil residual for each teacher--student pair. Each entry is the median over three seeds. Orth. denotes the orthogonal model.}
\label{tab:trained-toy-supp}
\end{table}

The inferred commutant dimension was three for all six orthogonal students and one for all six general students. Across the orthogonal students, the largest relative Frobenius error in reconstructing a student's own score matrices was at most $1.06\times10^{-14}$. For the general students, the pencil residual ranged from $0.600$ to $0.776$ (bounds rounded outwards). The orthogonal students trained on general teachers had held-out prediction errors of $0.315$--$0.436$, even though the learner recovered their fitted heads. All results use the fits obtained within the stated training budget.

\paragraph{Controlled value scaling.}
For each of eight seeds, we fixed a unit value direction and an independently sampled symmetric perturbation of unit Frobenius norm. In dimension two, we reused both directions at each value norm $a=1,10^{-1},\ldots,10^{-4}$. A unit vector perpendicular to $v$ attains the smallest singular value $\sqrt{2}\,a$ of the forward map $w\mapsto wv^\top+vw^\top$. As $a$ decreased, the measured inverse operator norm rose from $0.707107$ to $7071.07$. Its ratio to $1/(\sqrt{2}\,a)$ differed from one by less than $5\times10^{-16}$. For the eight sampled perturbations, the median amplification was $0.505$ at $a=1$ and increased by a factor of $10^4$ at $a=10^{-4}$.

\paragraph{Attention layers with shared or independent projection spaces.}
We constructed scaled dot-product attention layers with scalar readouts, $d=32$, four width-eight heads, $W_h=K_h^\top Q_h/\sqrt8$ and $v_h=V_h^\top o_h$. For each of 20 seeds, we partitioned a Haar basis into four groups spanning the key row spaces. In the first teacher, each head's query and value row spaces matched its key row space. In the second, we formed the query and value spaces by partitioning two independent Haar bases. All three projections had orthonormal rows with independent within-head rotations, and each $o_h$ was a unit vector. The Gaussian splitter returned four heads for every teacher with matching spaces and one component for every teacher with independent bases. On 100 fresh standard Gaussian two-token sequences per model, the median relative prediction RMSE was $2.10\times10^{-14}$ for the first family and $0.386$ for the second. In the second family, the median across teachers of the largest per-head score residual $\max_h\|W_h-P_h W_hP_h\|_F/\|W_h\|_F$ was $0.879$. Here $P_h$ projects onto the range of $W_h$, the subspace required for a full-width head.

\section{Other Head Geometries and Vector Outputs}
\label{sec:extensions-supp}

\subsection{Oblique Direct Sums}

Suppose the scalar model has $\R^d=U_1\oplus\cdots\oplus U_H$, where $d_h=\dim U_h$ and the summands need not be orthogonal. Assume
$\range(W_h)=U_h$, $v_h\in U_h\setminus\{0\}$, and
$W_\Sigma=\sum_h W_h$ is invertible. These conditions replace the orthogonal
support assumption in this subsection. The probes still give the symmetric
matrices $M_j$ in \eqref{eq:M-form-supp} and the repeated-token values give
$s=\sum_hv_h$. To separate oblique subspaces, solve for the linear space
\begin{equation}
\label{eq:oblique-algebra-supp}
\mathcal A=\{A\in\R^{d\times d}:AM_j=M_jA\T\text{ for every }j\}.
\end{equation}
Let the columns of $B$ form a basis adapted to the heads. Apply the congruence $M_j\mapsto B^{-1}M_jB^{-\mathsf T}$ to the measured matrices. It sends $wv\T$ to $(B^{-1}w)(B^{-1}v)\T$, making the head contributions block diagonal and giving the transpose in \eqref{eq:oblique-algebra-supp}.

\begin{theorem}
\label{thm:oblique-supp}
Under the hypotheses above, $d$ length-two affine Hessian calls and $d$
length-two value calls determine $H$, the oblique projections onto the heads
along the other summands, and all $(W_h,v_h)$ up to permutation.
Postprocessing takes polynomially many exact field operations, comparisons,
positive square roots, and real symmetric eigendecompositions.
\end{theorem}

\begin{proof}
Let $B=[B_1\ \cdots\ B_H]$ be any invertible matrix whose columns in $B_h$
form a basis of $U_h$. This basis is used only in the proof. For $w\in U_h$,
the choice $a=W_\Sigma^{-1}w$ gives $W_ha=w$ and $W_ga=0$ for $g\ne h$,
by uniqueness of direct-sum coordinates. Thus, for each $h$ and $w\in U_h$, we can isolate the matrix $wv_h\T+v_hw\T$ as a linear combination $M(a)=\sum_j a_jM_j$.

Write $u_h$ for the coordinates of $v_h$ in $B_h$. In the coordinates
$B^{-1}M(a)B^{-\mathsf T}$ an isolated star has only its $h$th block
$S_z=zu_h\T+u_hz\T$, with $z$ arbitrary in $\R^{d_h}$. Equation
\eqref{eq:oblique-algebra-supp} becomes
$D\widetilde S_z=\widetilde S_zD\T$, where $D=B^{-1}AB$ and $\widetilde S_z$ equals $S_z$ in block $(h,h)$ and zero elsewhere.
For $g\ne h$, the $(g,h)$ block of this identity gives $D_{g,h}S_z=0$ for every $z$. The vectors $S_zu_h=\|u_h\|^2z+(z\T u_h)u_h$ span $\R^{d_h}$ as $z$ varies. Taking $z\perp u_h$ spans $u_h^\perp$, and taking $z=u_h$ gives a nonzero multiple of $u_h$. Hence $D_{g,h}=0$, so $D$ is block diagonal.

In one block write $u=u_h$ and $D_h=D_{h,h}$. Taking $z=u$ shows $D_hu=c_hu$
for some scalar $c_h$. For arbitrary $z$ the equation then reduces to
\[
 (D_hz-c_hz)u\T=u(D_hz-c_hz)\T.
\]
This requires $D_hz-c_hz$ to be proportional to $u$. Consequently
$D_h=c_hI+u\ell_h\T$ with $\ell_h\T u=0$. Direct substitution verifies the
converse. Within each head, the product of any two remainders $u\ell_h\T$ is zero. It follows that $\mathcal A$ is a commutative algebra, with arbitrary
independent scalars $c_h(A)$ on the heads.

Define $T(A,A')=\operatorname{tr}(AA')$ on $\mathcal A$. The block formula
gives
\[
 T(A,A')=\sum_h d_h c_h(A)c_h(A').
\]
Its kernel $\mathcal N$ consists of the elements with all $c_h=0$ and satisfies $\mathcal N^2=0$. Hence $H=\operatorname{rank}T$. Two elements of $\mathcal A$ differ by an element of $\mathcal N$ exactly when their scalars agree on every head. This identifies the quotient $\mathcal A/\mathcal N$ with $\R^H$, where $T$ is a positive definite inner product. Linear systems using the observed $M_j$ give bases of $\mathcal A$ and $\mathcal N$, and representatives $D_1,\ldots,D_H$ of a quotient basis.

For each pair of distinct heads, some representative $D_k$ has different scalars on the two heads. Thus the root count in Lemma~\ref{lem:moment-supp} applies to $C(t)=\sum_{k=1}^Ht^{k-1}D_k$. To test $C=C(t)$, form the matrix $L$ of the map $[A]\mapsto[CA]$ on the quotient. In head coordinates this map multiplies coordinate $h$ by $c_h(C)$, so the eigenvalues of $L$ are exactly the $c_h(C)$.
If $G$ is the Gram matrix of $T$ in the quotient basis, then $GL=L\T G$
by commutativity and associativity. Compute the Cholesky factorization $G=R\T R$ using positive square roots. Since $RLR^{-1}$ is real symmetric and similar to $L$, a symmetric eigendecomposition gives the eigenvalues of $L$.
Test the integers in Lemma~\ref{lem:moment-supp} until $C(t)$ has $H$ distinct eigenvalues on the quotient. For $H=1$ the first candidate suffices.

On $U_h$, $(C-c_hI)^2=0$. On each $U_g$ with $g\ne h$, $C-c_hI$ is a nonzero scalar multiple of the identity plus a matrix whose square is zero, so it is invertible. Thus $\ker((C-c_hI)^2)=U_h$.
Joining bases of these kernels gives a matrix $\widehat B$. If $J_h$ is the
coordinate projector selecting its $h$th column group, then
$E_h=\widehat B J_h\widehat B^{-1}$ projects onto $U_h$ along the other
summands. These projectors generally are nonsymmetric. We obtain $v_h=E_hs$
and
\[
 E_h M_j E_h\T=(W_he_j)v_h\T+v_h(W_he_j)\T.
\]
The star inverse \eqref{eq:star-inverse-supp} recovers each column $W_he_j$.
The linear systems and the finite search have sizes polynomial in $d$.
\end{proof}

Allowing overlapping ranges can make length-two recovery impossible. For
two heads $(W,v)$ and $(-W,v)$ with $v\ne0$, the first-token weights are
$\sigma(t)$ and $\sigma(-t)$ for
$t=(x_1-x_2)\T W x_2$. Their sum is one, and so is the sum of the two
second-token weights. The total output is therefore $(x_1+x_2)\T v$ for
every $W$. Every nonzero choice of $W$ with $v\in\range(W)$ has coincident
head ranges. For example, replacing $W$ by $2W$ preserves all length-two
values and derivatives while changing both head score matrices.

\subsection{Vector-Valued Attention}

Consider an output in $\R^p$, $p\geq1$. Head $h$ now has a nonzero matrix
$V_h=[v_{h,1}\ \cdots\ v_{h,p}]\in\R^{d\times p}$ with each column in $U_h$.
The $k$th component of the model is \eqref{eq:multi-head-supp} with values
$v_{h,k}$. We return to mutually orthogonal $U_h$ and require
$W_h=P_hW_hP_h$ with $\range(W_h)=U_h$. Individual columns of $V_h$ may
vanish, even for several heads in the same output coordinate.

\begin{proposition}
\label{prop:vector-supp}
The $d$ vector responses at repeated tokens and the coordinate Hessians of
the $d$ length-two probes recover all head subspaces, $W_h$, and $V_h$ up
to permutation. A vector-valued oracle returns $p$ scalar values per value
call and $p$ symmetric $d\times d$ matrices per Hessian call. With an oracle
returning one output coordinate per call, this construction uses $pd$ scalar
values and $pd$ coordinate Hessian calls.
\end{proposition}

\begin{proof}
Let $M_{j,k}=4\nabla^2 F_{j,k}(0)$, where $F_{j,k}$ is the $k$th coordinate
of the probe. By \eqref{eq:M-form-supp}, its summands are
$(W_he_j)v_{h,k}\T+v_{h,k}(W_he_j)\T$. Compute the joint commutant over all
$j,k$. For each head $h$, choose a coordinate $k$ with $v_{h,k}\ne0$. For $a\in U_h$, all other heads vanish from $\sum_j a_j M_{j,k}$. As $a$ varies, $w=W_ha$ ranges over $U_h$, giving all matrices $wv_{h,k}\T+v_{h,k}w\T$ on that head. The block argument in Theorem~\ref{thm:splitting-supp} now forces each diagonal block of a commuting matrix to be scalar and each off-diagonal block to vanish. Thus the joint commutant is $\spann\{P_h\}$. The moment-curve search recovers its projectors.

The repeated-token responses give the rows of $V_\Sigma=\sum_h V_h$.
Thus $V_h=P_hV_\Sigma$ is known. For each head select any nonzero column
$v_{h,k}$ and apply \eqref{eq:star-inverse-supp} to
$P_hM_{j,k}P_h$ for all $j$. The usable coordinate may vary from one head
to the next.
\end{proof}

From the recovered $V_h$ we can choose a linear combination of the output coordinates with a nonzero value vector on every head. For weights $b(t)=(1,t,\ldots,t^{p-1})\T$, the value vector on head $h$ is $V_h b(t)$. At least one entry is a nonzero polynomial of degree at most $p-1$. Across $H$ heads, at most $H(p-1)$ real numbers $t$ can make any of these vectors zero. Testing the integers $1,\ldots,H(p-1)+1$ and checking all $V_h b(t)$ therefore finds suitable weights. A single output coordinate chosen in advance can give one head zero contribution for every input.

\subsection{Oblique and Vector-Output Recovery Checks}
\label{sec:extension-checks-supp}

We generated 30 rational oblique examples and 20 rational vector-output
examples across the head-dimension profiles $(2,1)$, $(2,1,1)$, $(2,2)$,
and $(3,1)$. Both solvers received only the analytic length-two probe
matrices and repeated-token responses. To compare the recovered parameters
with the generating model, we matched the resulting heads up to permutation
and checked equality entry by entry with exact rational arithmetic.

In all 30 oblique examples the trace pairing gave the true head count.
The solver factored the quotient characteristic polynomial over the
rationals, recovered the oblique projectors from generalized eigenspaces,
and recovered every score matrix and value vector exactly. In 28 of the 30 cases, at least one ordinary eigenspace of the selected matrix had smaller dimension than its head subspace. Computing $\ker((C-c_hI)^2)$ recovered the full subspace in those cases.
In all 20 vector-output examples, the first head contributed zero to the first of three output coordinates. The Hessians of this coordinate alone had a commutant of dimension 5, 6, or 10, although the models had only 2 or 3 heads. Using all three coordinates recovered every projector, score matrix, and value matrix exactly.
The archive contains the generators, seeds, and per-instance results.

\section{Scope and Limitations}

A head with $v_h=0$ contributes zero for every input, so its score matrix is unobservable. Under orthogonality and two-sided score support, a probe direction in $U_h$ affects only head $h$. When the columns of each $W_h$ span $U_h$ (full excitation), the probe matrices separate all heads. Theorem~\ref{thm:singular-criterion-supp} gives the exact conditions for separation when some score blocks are singular.

The main theorem recovers the merged parameters of a scalar-output layer from inputs we choose, under the stated head assumptions. With noisy observations, the error bounds depend on the commutator gap and the norms of the head value vectors. Given the head count $H\ge2$ and a bound on the commutant estimation error, Proposition~\ref{prop:observable-selector-supp} tests whether the observed eigenvalue gaps are large enough to certify the estimated head projectors. Proposition~\ref{prop:parameter-errors-supp} bounds score recovery error when the error bound for the value vector is smaller than its norm. As the gap between these quantities shrinks, the denominator of the score bound approaches zero. Stability for oblique head ranges and recovery under general model misspecification remain open.

The training experiments measure how accurately our queries recover the parameters of small synthetic layers after training.
\end{document}